\documentclass[10pt,twocolumn,letterpaper]{article}

\usepackage[pagenumbers]{cvpr} %

\usepackage[T1]{fontenc}
\usepackage{graphicx}
\usepackage{booktabs}
\usepackage{colortbl}
\usepackage{fontawesome}
\usepackage{placeins}

\newcommand{\insecref}[1]{~\cref{#1}}
\newcommand{\oldcref}[1]{\cref{#1}}
\usepackage{tikz}
\usepackage{pgfplots}
\pgfplotsset{compat=1.17}
\usepackage{iftex}
\ifLuaTeX
    \usepackage{emoji}
    \usepackage{fontspec}
\else
    \usepackage{newtxtext,newtxmath}
    \newcommand\emoji[1]{\includegraphics[height=1em]{emojis/#1.png}}
\fi
\usepackage{amsmath}
\usepackage{amssymb}                        %
\usepackage{pifont}%
\newcommand{\cmark}{\emoji{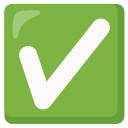}}
\newcommand{\xmark}{\emoji{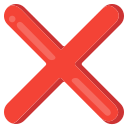}}
\usepackage{float}

\usepackage{makecell, multirow, tabularx}
\usepackage{xspace}
\newcolumntype{Y}{>{\centering\arraybackslash}X}
\newcolumntype{Z}{>{\raggedleft\arraybackslash}X}
\usepackage{array}
\newcolumntype{P}[1]{>{\centering\arraybackslash}p{#1}}
\newcolumntype{M}[1]{>{\centering\arraybackslash}m{#1}}
\newcommand{\tableclasslabel}[1]{\rotatebox[origin=c]{30}{\normalsize #1}}

\usepackage{microtype}
\usepackage{todonotes}
\usepackage{siunitx}

\definecolor{darkgreen}{rgb}{0.07, 0.46, 0.13}
\definecolor{darkorange}{rgb}{0.96, 0.54, 0.01}
\definecolor{lightgreen}{rgb}{0.29,0.8,0.35}
\definecolor{lightgrey}{rgb}{0.66,0.64,0.64}
\definecolor{lightblue}{rgb}{0.29,0.52,0.80}
\definecolor{bronze}{rgb}{0.8, 0.5, 0.2}
\definecolor{silver}{rgb}{0.75, 0.75, 0.75}
\definecolor{goldenyellow}{rgb}{1.0, 0.84, 0.0}

\definecolor{colStruct}{HTML}{FFA500}   %
\definecolor{colFurn}{HTML}{FFC72C}     %
\definecolor{colAppl}{HTML}{FF4433}     %
\definecolor{colDecor}{HTML}{66C2A5}    %
\definecolor{colLight}{HTML}{E78AC3}    %
\definecolor{colTable}{HTML}{C19A6B}    %
\definecolor{colKitchen}{HTML}{8DA0CB}  %
\definecolor{colNA}{HTML}{B3B3B3}     %
\definecolor{colMisc}{HTML}{ADD8E6}       %
\usetikzlibrary{patterns}
\usepackage{enumitem}
\usepackage{wrapfig}

\definecolor{cvprblue}{rgb}{0.21,0.49,0.74}
\usepackage[pagebackref,breaklinks,colorlinks,allcolors=cvprblue]{hyperref}

\title{PICS: a billion-scale 3D point cloud dataset of synthetic indoor environments}

\author{Maxime Mérizette\textsuperscript{1,2}, Nicolas Audebert\textsuperscript{3}, Pierre Kervella \textsuperscript{1}, Jérôme Verdun\textsuperscript{1}
	\\
\textsuperscript{1} CNAM, GeF, UR4630, France \quad
\textsuperscript{2} QUARTA, France\\
\textsuperscript{3} Univ. Gustave Eiffel, Géodata Paris, IGN, LASTIG, France
}

\begin{document}
\maketitle

\begin{abstract} %
    Semantic and instance segmentation of 3D point clouds is fundamental to applications such as autonomous driving, robotics, and Building Information Modeling (BIM).
    Indoor point clouds in particular remain challenging due to their high density of small objects.
    Benefiting from deep learning in these scenarios requires alleviating the cost of point cloud acquisition and labeling at a large scale.
    We present PICS (\emph{\textbf{P}rocedural \textbf{I}ndoor Point \textbf{C}loud \textbf{S}ynthesis}), a dataset entirely generated and labeled without any human input, focusing on challenging indoor residential environments.
    PICS achieves a high-level of diversity thanks to procedural generation, allowing us to generate a virtually infinite number of 3D scenes without human action.
    We then produce realistic 3D point clouds using physics-based simulation based on virtual TLS sensors, to reproduce the high-density clouds, artifacts and occlusions found in real scans.
    PICS covers more than 65 billion points over \SI{100000}{\meter\squared}, labeled across 80 semantic classes, thus making it the largest indoor synthetic point clouds dataset for instance and semantic segmentation.
    We show that PICS can serve as a pretraining dataset for semantic segmentation of 3D indoor point clouds benchmarks, such as S3DIS, INLUT3D and 3DSES.
    Our experiments demonstrate that pretraining on PICS achieves on par or better performance compared to models pretrained on real datasets (\eg, ScanNet), improving mIoU by $+3.6$\% on average across INLUT3D and 3DSES.
    Additionally, we show that PICS surpasses training from scratch by $+14.3$\% on average, cutting down on training times.
    We release PICS, both the labeled point clouds and the original 3D scenes, at \href{https://merizetm.github.io/PICS/}{https://merizetm.github.io/PICS}.%
    
\end{abstract}

\section{Introduction}

\begin{figure} %
    \centering
    \begin{subfigure}[b]{.9\linewidth}
        \centering
        \includegraphics[trim={4.9cm 0cm 6.3cm 0cm}, clip, width=\textwidth]{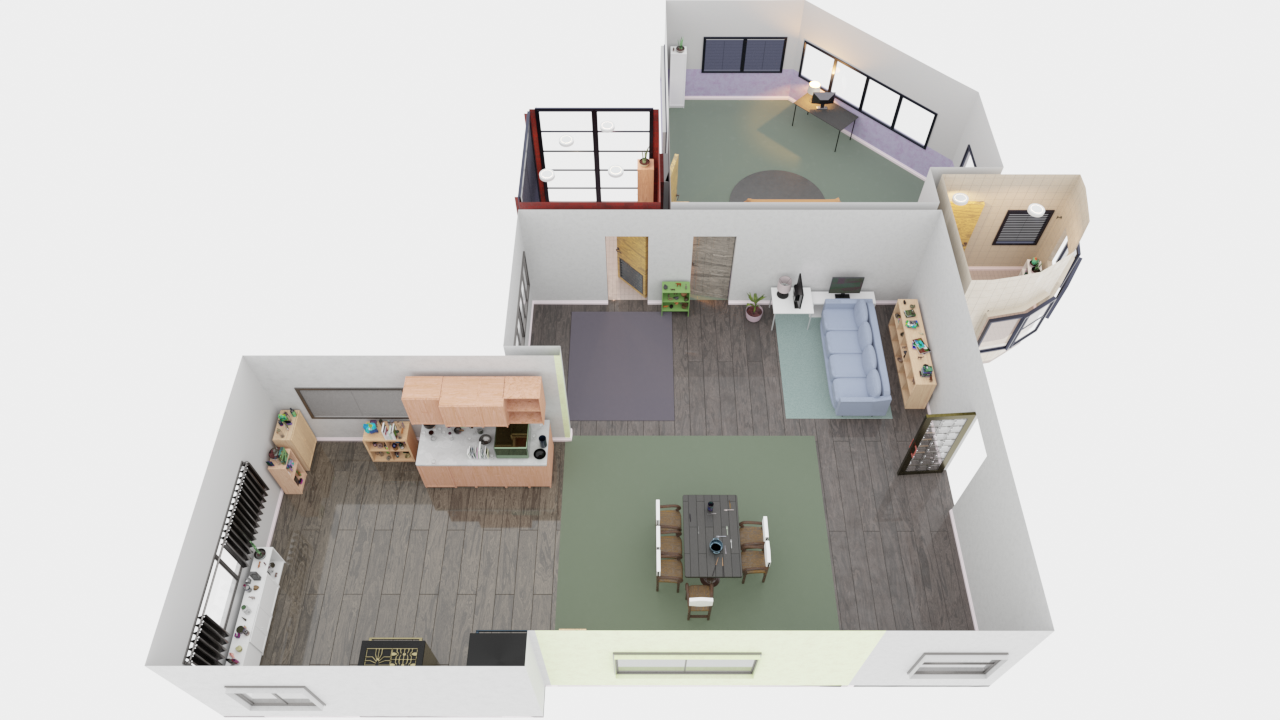}
        \caption{\scriptsize Blender scene procedurally generated by Infinigen}%
        \label{fig:blender_scene}
    \end{subfigure}
    \begin{subfigure}[b]{0.48\linewidth}
        \centering
        \includegraphics[trim={25cm 0cm 16cm 0cm}, clip, width=\textwidth]{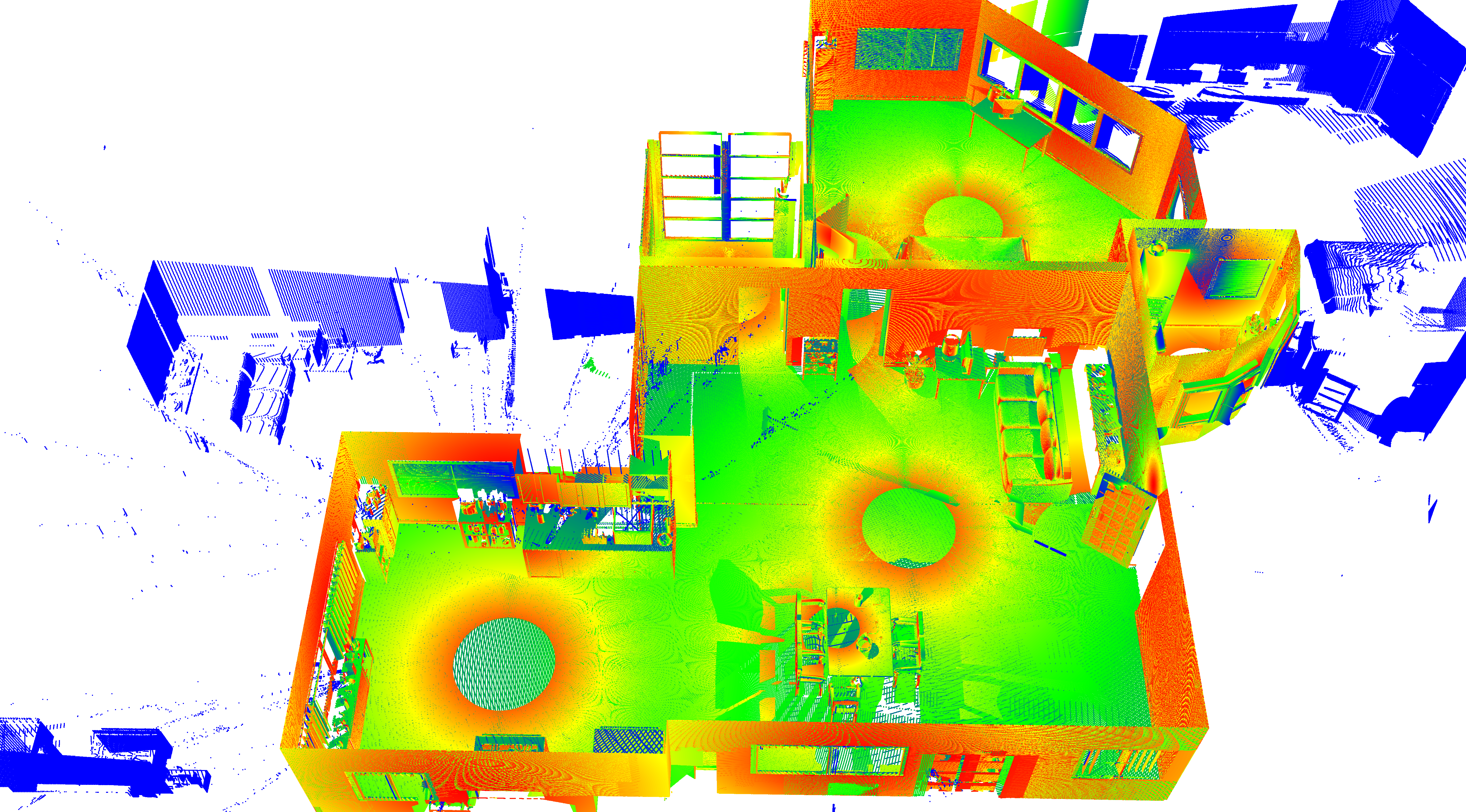}
        \caption{\scriptsize Point cloud with simulated intensity}
        \label{fig:3dpointclouds_withintensity}%
    \end{subfigure}%
    \hspace{.02\linewidth}%
    \begin{subfigure}[b]{0.48\linewidth}
        \centering
        \includegraphics[trim={25cm 0cm 16cm 0cm}, clip, width=\textwidth]{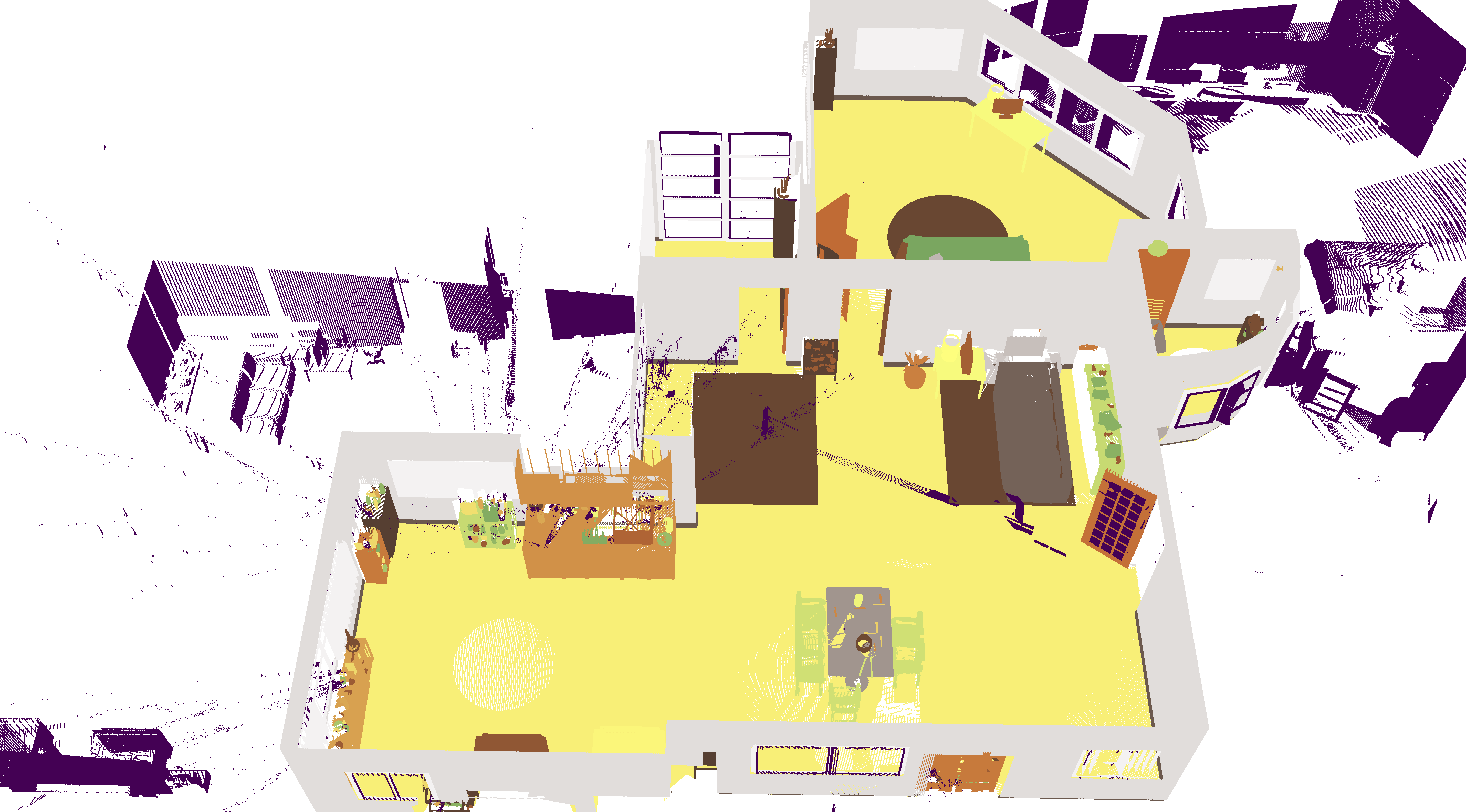}
        \caption{\scriptsize Point cloud with semantic labels}
        \label{fig:3dpointclouds_with_semantic}%
    \end{subfigure}
    \caption[Modalities of PICS.]{Example scene from PICS. Blender scenes (a) are generated using Infinigen \cite{infinigen2024indoors}. Then, the BLAINDER virtual TLS \cite{blainder} scans the indoor environment to simulate (b) synthetic point clouds with intensity, automatically labeled with (c) instance identifiers and semantic classes.}
    \label{fig:main_PICS}
    \vspace{-1em}
\end{figure}

\label{sec:intro} 
    Semantic segmentation of 3D point clouds is an essential stage of many computer vision pipelines in autonomous driving and navigation, remote sensing, robotics, and building management.
    In the last decade, conventional methods relying on hand-crafted features have been steadily eclipsed by deep models trained on increasingly larger \emph{labeled} datasets.
    Yet, collecting such datasets is not straightforward. 3D point cloud acquisition is expensive, involving specialized sensors (ALS, TLS, stereo-photogrammetry), and labeling requires experienced users~\cite{griffiths_synthcity_2019}.
    This limits the number of available labeled datasets, \eg compared to 2D computer vision where data is more readily available and easier to annotate.
    For example, annotating SemanticKITTI~\cite{behley_towards_2021} required \num{1700} hours of labour for \num{518} tiles of \SI{10000}{\meter\squared}.
    This cost explodes with high-density indoor clouds, \eg labeling ScanNet required over \num{500} hours for \num{1513} scans of \SI{50}{\meter\squared}~\cite{Dai_2017_CVPR}.
    As models become increasingly data-hungry, newer methods~\cite{wu2024ppt, wu2024ptv3} rely on alternative strategies such as training on multiple datasets.
    This situation is dire for specialized domains, such as indoors environments.
    Indeed, aerial laser scanning (ALS) makes it easier to cover large areas~\cite{yuto_dataset, varney_dales_2020, gaydon2024fractal}.
    Similarly, autonomous driving since long moved from the seminal KITTI dataset~\cite{geiger_vision_2013} to large-scale \emph{in situ} acquisitions~\cite{huang_apolloscape_2018,caesar_nuscenes_2020,wilson_argoverse_2023}.
    Yet, indoor environments have not received the same attention, despite their prevalence in residential and industrial robotics.
    While the industry relies on terrestrial and mobile laser scanning (TLS/MLS), many academic indoor datasets still use photogrammetry or short-range depth scanners, \eg NYUv2~\cite{silberman_nyuv2_2011}, S3DIS~\cite{armeni_3d_2016}, and ScanNet~\cite{Dai_2017_CVPR}.
    This results in point clouds that do not exhibit the same densities, occlusion patterns and artifacts as real data.
    While some efforts have been made to introduce larger indoor TLS/MLS datasets, \eg ScanNet++~\cite{yeshwanth2023scannet++}, LiDAR-Net~\cite{guo_lidarnet_2024} and 3DSES~\cite{merizette_3dses_2025}, these still pale in area covered. %
    
    Meanwhile, using synthetic data to train deep models has been successfully applied to text recognition~\cite{Jaderberg2014SyntheticDA} and localization~\cite{Gupta16}, 2D object detection~\cite{tremblay_syntheticdata, theodore_syntheticdata} and segmentation~\cite{Ros_2016_CVPR, roberts_hypersim_2021}, and even 3D semantic segmentation of outdoor scenes~\cite{griffiths_synthcity_2019, synthmantic_lidar}. Indeed, video games and land surveys are a trove of 3D environments in which to simulate point cloud acquisition~\cite{griffiths_synthcity_2019}.
    For example, datasets such as SynthCity~\cite{griffiths_synthcity_2019} and Synthmantic~\cite{synthmantic_lidar} are respectively based on Blender and the CARLA simulator~\cite{carla_simulator}.
    However, these datasets focus on the urban \emph{outdoors}, as most others in the 3D literature (cf.\insecref{sec:relatedworks_existingdataset}).
    Because point density, object shapes, and sizes of outdoor MLS point clouds differ from indoor TLS scans, this limits the transferability of outdoor datasets to indoor applications.

    Therefore, we introduce the \textit{\textbf{P}rocedural \textbf{I}ndoor Point \textbf{C}loud \textbf{S}ynthesis} (PICS) dataset, and its pipeline to create virtually infinite diverse and realistic synthetic TLS point clouds of indoor environments (cf.\insecref{fig:main_PICS}).
    We procedurally generate 387 residential scenes covering $\geq$\SI{100000}{\meter\squared}, filled with plausible floor plans, furniture, and trinkets.
    We then simulate realistic indoor LiDAR acquisitions that reproduce with high fidelity the occlusions, artifacts and densities from real point clouds.
    PICS consists of fully annotated virtual TLS point clouds -- at the instance and class levels -- with a long-tail distribution and a large number of small objects (\eg, books, forks, desk lamps and spoons).
    We release PICS to enable pretraining deep models on TLS indoor point clouds, facilitating their transfer to smaller specialized datasets.

\section{Previous works}\label{chap3_sec2_previous_work}

\subsection{3D scene generation}\label{3d_scene_generation}
       The first step of simulating 3D point clouds consists in laying out a 3D scene. Yet, manual modeling is a time-consuming and skilled task, particularly challenging for detailed scenes with many smaller objects, such as residential interiors.
       To generate large amounts of data, we aim for a fully automated pipeline, \ie using methods that do not rely on human intervention.
       This deviates from previous works that relied on environment artists to create synthetic indoor datasets, such as InteriorNet~\cite{InteriorNet18}, Structured3D~\cite{vedaldi_structured3d_2020}, HyperSim~\cite{roberts_hypersim_2021}, 3D-Front~\cite{3dfront_2021}, HSSD-200~\cite{khanna2023hssd}, and BelHouse3D~\cite{raman_kumar_belhouse3d_2024}, which use human-created assets and 3D environments modeled by professional designers (see Appendix A for details). %

        \paragraph{Neural 3D based generation methods} Various works attempt to generate indoor scenes using deep models trained on 3D data~\cite{wen20253dscenegenerationsurvey}, \eg FastSynth~\cite{ritchie_2019}, LayoutEnhancer~\cite{layout_enhancer}, ATISS~\cite{Paschalidou2021NEURIPS}, and SceneFormer~\cite{scene_former} use deep models to edit 3D scenes by inserting objects.
        Subsequent works built upon 3D text-conditioned diffusion models scaled this idea to scene generation, \eg FactoredScenes~\cite{factoredscenes_2025} and SceneFactor~\cite{Bokhovkin_2025_CVPR}.
        However, text prompts gives limited compositional control.
        In contrast, PlanIT~\cite{planit_2019} and SceneHGN~\cite{gao2023scenehgn} separate layout generation (\eg as a graph) and object placement.
        This led to generative models conditioned on semantic layout, either 2D~\cite{chen2023sd} or 3D~\cite{Comp3D_2024, yang2024scenecraft,SpatialGen}, resulting in improved control and more coherent object placement.
        Nonetheless, they require lots of training data and costly GPU compute.

        \paragraph{Procedural generation}
        Procedural generation is a convenient alternative to create 3D scenes without training data. Objects are created and placed based on predefined rules and constraints, allowing for infinite variations of scenes without the need for real scans or manual modeling.
        One early example used a constraints solver to compose 3D environments~\cite{Xu2002ConstraintBasedAP}. Some works combine real scans with a library of objects and some placement rules, \eg  SceneNet~\cite{Handa2016SceneNetAA} which combines the Stanford Database~\cite{2012_scenesynth}) and a placement optimization algorithm based on hierarchical simulated annealing.
        Others use automated layouts, \eg LUMINOUS~\cite{luminous_dataset} which that uses stochastic scene generation to satisfy users' requirements, or Procthor~\cite{deitke_2022} that use multi-stage conditional sampling to iteratively define a comprehensive indoor layout, beginning with a floor plan, incorporating walls and doors, and subsequently adding objects. %
        More recently, Infinigen~\cite{infinigen2023infinite} introduced a rule-based procedural generation algorithm for outdoor scenes implemented in Blender~\cite{blender}. Its process does not rely on external assets, instead all objects and textures are procedurally generated based on mathematical rules and layout constraints. %
        It has been extended to indoor scenes with Infinigen Indoors~\cite{infinigen2024indoors}, focusing on residential environments. This serves as the basis of our synthetic data generation pipeline.
        Other recent works leverage LLMs to generate layouts from prompts (\eg GraphDreamer~\cite{gao2024graphdreamer}, LayoutGPT\cite{feng2024layoutgpt}, SceneScript~\cite{Scene_script_aria_dataset}, SceneSmith~\cite{scenesmith2026}), or to adjust parameters of rule-based methods (Holodeck~\cite{Yang_2024_CVPR}). 
        While effective, these approaches can produce unnatural placements~\cite{ling2025scenethesislanguagevisionagentic}. %
        Our approach to produce PICS does not depend on a specific generator, and could easily be extended to these newer ones.

    \subsection{From 3D scenes to synthetic point clouds}\label{sec:related_works_virtual_sensor}

    Once a 3D scene has been generated, there are multiple options to produce a synthetic point cloud.
    A naive approach consists in sampling points on labeled meshes. %
    This is often used to create synthetic datasets of buildings based on 3D models~\cite{ernesto_bimsample,bim_sampling}, \eg in the heritage field~\cite{heritage_synthetic_dataset}.
    Sampling, however, results in homogeneous and ``perfect'' point clouds with no artifacts and occlusions, that are far from realistic.

    Data-driven point cloud generation is a popular alternative, typically using deep generative models, \eg convolutional deep belief networks~\cite{3D_shapenets_2015}, GANs~\cite{Achlioptas2017LearningRA}, normalizing flows~\cite{pointflow_2019} or autoencoders~\cite{ZAMORSKI2020102921}.
    These methods tend to focus on single objects and are difficult to scale to complex 3D scenes.
    Recent works have used Neural Radiance Fields (NeRFs) to generate realistic synthetic LIDAR data for use in autonomous driving~\cite{zhang2023nerf, lidar4d}. Another approach, SemCity~\cite{lee2024semcity}, generates outdoor point clouds with diffusion models for inpainting (adding objects) and outpainting (enlarging the scene).
    The main drawbacks of these methods are the necessity to learn from large existing datasets, and the lack of fine-grained compositional control on the scene structure.
    
    Meanwhile, simulating laser scans started two decades ago, when first works simulated ALS~\cite{Lohani2007GENERATINGLD} %
    data for tree height estimation~\cite{kukko_smallfootprint}.
        Hodge~\cite{HODGE2010227} is one of the first TLS simulator, but it was designed for small scenes ($< 1\times 1 m$). %
        Specialized TLS simulators accounting for 3D geometry were then introduced~\cite{Kim2009DataSO}, often focusing on LiDAR/tree interaction~\cite{wang_2013}.
        More virtual sensors have since been developed: Blensor~\cite{blensor}, HELIOS~\cite{helios}/HELIOS++~\cite{heliosPlusPlus}, and BLAINDER~\cite{blainder}.
        They support various TLS, MLS and ALS, including rotating LiDAR and time-of-flight (ToF) cameras, while also simulating physics effects such as ray reflections.
        Blensor and BLAINDER integrate with Blender~\cite{blender}, enabling the reuse of existing 3D scenes.
        We use BLAINDER in our work as it supports more customization and environmental conditions (\eg rain, fog). Using such a virtual sensor allows us to emulate scanning artifacts (``ghosts'' and reflection noise) present in real data.
        This follows previous works that leveraged LiDAR simulation to create training data, \eg SqueezeSeg~\cite{wu2017squeezeseg}  and Yue et al.~\cite{yue2018lidar} which simulated LiDAR data for autonomous driving from Grand Theft Auto V, %
        or Synthmantic~\cite{synthmantic_lidar} which did the same with the CARLA~\cite{carla_simulator} simulator.
        Nonetheless, these tools are dedicated to autonomous driving, and not directly applicable to indoor environments.

    \subsection{Synthetic point cloud datasets}\label{sec:relatedworks_existingdataset}
        A key bottleneck to improve the accuracy of point cloud segmentation models is the availability and the accuracy of labeled data.
        Various works have investigated the generation of synthetic data to train (deep) models as solution. This section discusses the relevant synthetic datasets, which characteristics are summarized in \insecref{tab:existing_datasets}.

\begin{table}[t]
\caption[Comparison of the characteristics of various synthetic point cloud datasets from the literature.]{Comparison of synthetic point cloud datasets. PICS is the only \textit{indoor} synthetic dataset acquired by a \textit{virtual TLS}. It surpasses other indoor datasets in classes, surface \& points, thanks to its very high density. It is also the only dataset simulating LiDAR \textit{intensity}.}
\label{tab:existing_datasets}

    \label{tab:existing_datasets_synthetic3d}
    \resizebox{\linewidth}{!}{%
    \setlength{\tabcolsep}{1pt}
    \begin{tabular}{lcccccccc}%
        \toprule
        &
        \textbf{Name} &

        \textbf{Classes} &
        \textbf{Points (M)} &
        \textbf{RGB} &
        \textbf{I} &
        \textbf{R/S} &
        \textbf{Simulator} & 
        \textbf{Source} \\
        \midrule
    
        \multirow{8}{*}{\rotatebox[origin=c]{90}{\scriptsize{Outdoor}}} &
        PreSIL \tiny \cite{Hurl2019PreciseSI}  & 12 & NA & \cmark & \xmark & S & GTA+simulator & MLS \\
        &SynthCity \tiny \cite{griffiths_synthcity_2019} & 9 %
                    & 368 & \cmark & \xmark & S & Blensor & MLS \\
        &KITTI-CARLA \tiny  \cite{deschaud_kitti_carla} & 23 %
                    & 4500 & \cmark & NA  & S & CARLA & MLS \\ %
        &Paris-CARLA-3D \tiny \cite{deschaud2021pariscarla3d} & 23 %
                    & 700 & \cmark & \xmark & R+S & CARLA & MLS \\ %
        &SynLiDAR \tiny \cite{xiao2022transfer} & 32 %
                    & 19482 & \xmark & \cmark & S & AirSim & MLS \\
        &SP3D \tiny \cite{lytkin_saint_2023} & 10 %
                    & 34 & \xmark & \cmark & R+S & HELIOS++ & MLS \\ %
        &Synthmantic LIDAR \tiny \cite{synthmantic_lidar} & 30 %
                    & 7.2  & \xmark & \xmark & S & CARLA & MLS \\
        &HQSLiDAR \tiny \cite{Chen2026Simulated} & 29 %
                    & NA  & \xmark & \xmark & S & CARLA & MLS \\
        \midrule
        \multirow{4}{*}{\rotatebox[origin=c]{90}{\scriptsize{Indoor}}} &
        Structured3D \tiny \cite{vedaldi_structured3d_2020} & 25 & NA & \cmark & \xmark & S & Photogrammetry & Images \\
        & BelHouse3D \tiny \cite{raman_kumar_belhouse3d_2024} & 19 %
                    & 1310 & \xmark & \xmark  & S & Sample & 3D model \\
        & SPC \tiny \cite{spc_bim_to_dataset} & 5 & 8750 & \xmark & \xmark & S & HELIOS++ & TLS \\
        &\textbf{PICS} (ours) & \textbf{80} %
                    & \textbf{>65000} & \xmark & \cmark & S & BLAINDER & TLS \\
        
        \bottomrule   
        
    \end{tabular}
    }

    \medskip
    {\footnotesize I: Intensity. NA: information Not Available. R: real. S: synthetic} 
    \vspace{-1em}

\end{table}

    \paragraph{Outdoor synthetic datasets}
        Outdoor datasets often target autonomous driving, depicting urban environments simulated with a virtual MLS sensor.
        One early example is SynthCity~\cite{griffiths_synthcity_2019}, combining 3D Blender scenes and Blensor to produce synthetic RGB point clouds.
        Competitors such as KITTI-CARLA~\cite{deschaud_kitti_carla}, Paris-CARLA-3D~\cite{deschaud2021pariscarla3d}, SynthmanticLiDAR~\cite{synthmantic_lidar} and HQSLiDAR~\cite{Chen2026Simulated}, are all based on CARLA. %
        Meanwhile, Presil~\cite{Hurl2019PreciseSI} and GTASynth~\cite{gtasynth_2022} simulate point clouds from GTA V.
        SP3D~\cite{lytkin_saint_2023} uses an HELIOS++ virtual sensor on manually created Blender scenes.
        Finally, SynLiDAR~\cite{xiao2022transfer} uses scenes created by professionals in UE4~\cite{unrealengine} and AirSim~\cite{airsim}. 
        Only SP3D and SynLiDAR includes LiDAR intensity, despite this information being known to help discriminate different materials.
        Unfortunately, outdoor datasets poorly transfer to indoor tasks.
        Indeed, MLS differs from TLS in its occlusion patterns, artifacts and point density.
        In addition, urban outdoor scenes simply do not have the same level of details as indoor point clouds.

    \paragraph{Indoor synthetic datasets}\label{indoor_synthetic_dataset}
        Structured3D~\cite{vedaldi_structured3d_2020} is a synthetic dataset of labeled photorealistic indoor images of professional house designs. %
        While it does not provide XYZ point clouds, some authors~\cite{yang_swin3d_2023, wu2024ptv3} used it to pretrain segmentation models by reconstructing the point clouds from the RGB-D images and camera parameters. %
        Similarly, Hypersim is a synthetic dataset of 2D renderings~\cite{roberts_hypersim_2021} of indoor scenes from professional artists. %
        Closer to our work, BelHouse3D~\cite{raman_kumar_belhouse3d_2024} is a synthetic indoor dataset designed for 3D semantic segmentation. It was constructed using a real-world environment comprising 32 Belgian houses, acquired with an RGB-D sensor and then modeled in Blender. %
        XYZ point clouds were obtained by sampling points on the surfaces of the 3D objects. %
        Its main competitor is SPC~\cite{spc_bim_to_dataset}, which simulates point clouds with HELIOS++ in existing 3D buildings models. %
        Both BelHouse3D and SPC cover a limited area, focus on a small number of structural classes(\eg ``covering'', ``floor'', ``wall'', \etc), and forego the diversity of small objects that clutter real-world scans. %

        In comparison, PICS is unique since it is the only synthetic indoor dataset containing:
        \begin{itemize}
            \item 3D point clouds simulated by a virtual TLS, including scanning artifacts,
            \item realistic LiDAR intensity for every point based on physics,
            \item 80 semantic classes from structural (walls, floors) to very small objects (\eg spoons),
            \item high density point cloud with over \SI{65}{\text{billion}} points and more than 380 scenes.
        \end{itemize}

        \subsection{Pretraining for 3D point cloud segmentation}\label{3d_pretraining_previous_work}
            Since AlexNet~\cite{krizhevsky_imagenet_2012}, fine-tuning pretrained deep models has been common practice in computer vision.
            It especially gained traction with self-supervised learning, where a model is first trained on large, unlabeled, dataset, and then fine-tuned on a small, supervised, dataset.
            3D point cloud segmentation is not an exception to this trend, with notable pretrained strategies including FoldingNet~\cite{foldingnet_2018}, PointBert~\cite{yu2021pointbert}, PointMAE~\cite{pang2022masked} and 3D-JEPA~\cite{hu20243djepajointembeddingpredictive}, which are all pretrained on ShapeNet~\cite{shapenet2015}, comprised of single objects.
            PointContrast~\cite{PointContrast2020} and MSC~\cite{msc_2023} both used ScanNet to pretrain their contrastive methods and showed that pretraining deep models helps in low-data regimes.
            Supervised pretraining is also common.
            For example, Point Prompt Training (PPT)~\cite{wu2024ppt} pretrains its model on a mix of three indoor datasets (ScanNet, S3DIS, Structured3D). This strategy was successfully applied to outdoor datasets~\cite{wu2024ptv3} and to more datasets with Sonata~\cite{wu2025sonata} and Utonia~\cite{zhang2026utonia}.
            Utonia in particular %
            is pretrained on seven indoor, four outdoor and four object-level datasets using 64 GPUs.
            This shows the limit of depending on real data, as Utonia covers nearly all commonly available 3D point clouds datasets.
            In comparison, synthetic datasets makes it possible to pretrain supervised models without relying on real data.
            This is the approach followed by Swin3D~\cite{yang_swin3d_2023} and PTv3~\cite{wu2024ptv3}, which pretrain on Structured3D before fine-tuning on real datasets.
            We show in \cref{sec:experiments} that this strategy is viable, and that PICS is a strong contender as such a pretraining dataset.

\section{Procedural Indoor Point Cloud Synthesis}

        This section presents our framework for generating synthetic point clouds. First, we focus on generating 3D synthetic indoor environments (\oldcref{sec_methods_3d_scene_generation}). Second, we use a virtual TLS sensor to produce synthetic indoor point clouds (\oldcref{sec_methods_3d_pointclouds_raycasting}).

        \subsection{Generating 3D scenes} \label{sec_methods_3d_scene_generation}
        
\begin{figure}[t]
    \centering
    \begin{subfigure}[b]{0.49\linewidth}
        \centering
        \includegraphics[width=\textwidth]{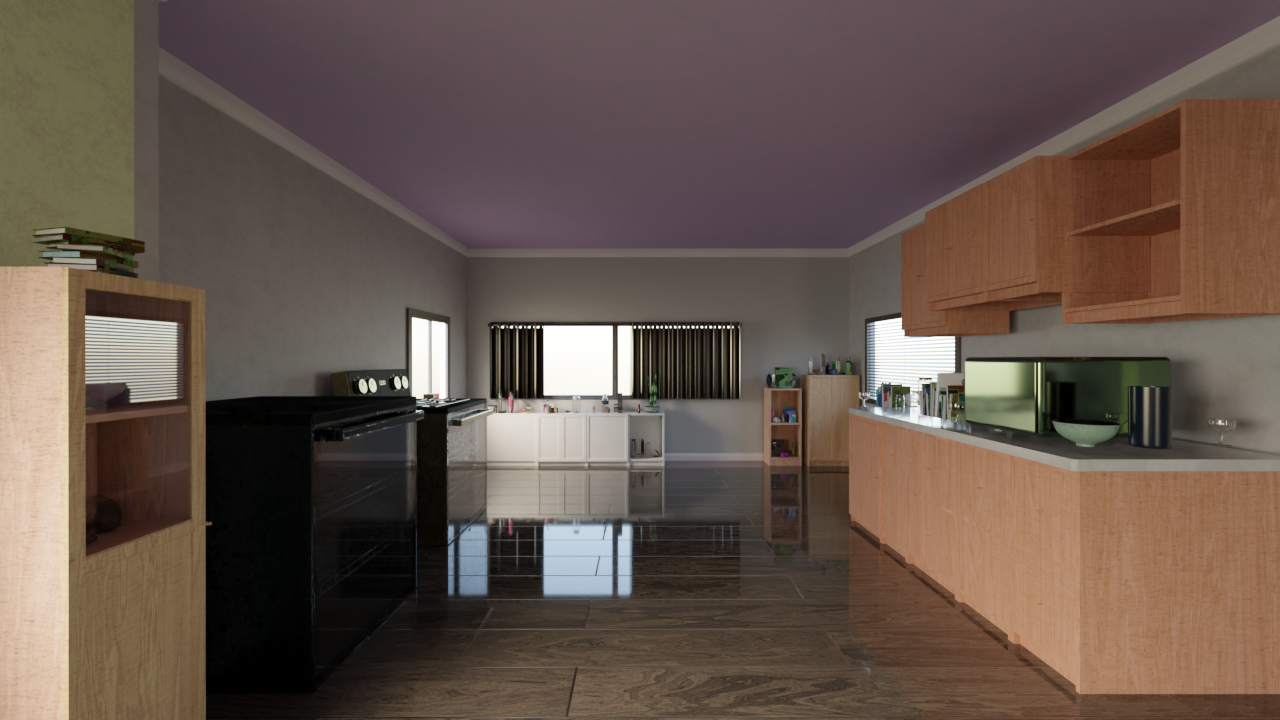}
        \caption{Kitchen}\vspace{4pt}
        \label{fig:indoor_renderv1}
    \end{subfigure}
    \begin{subfigure}[b]{0.49\linewidth}
        \centering
        \includegraphics[width=\textwidth]{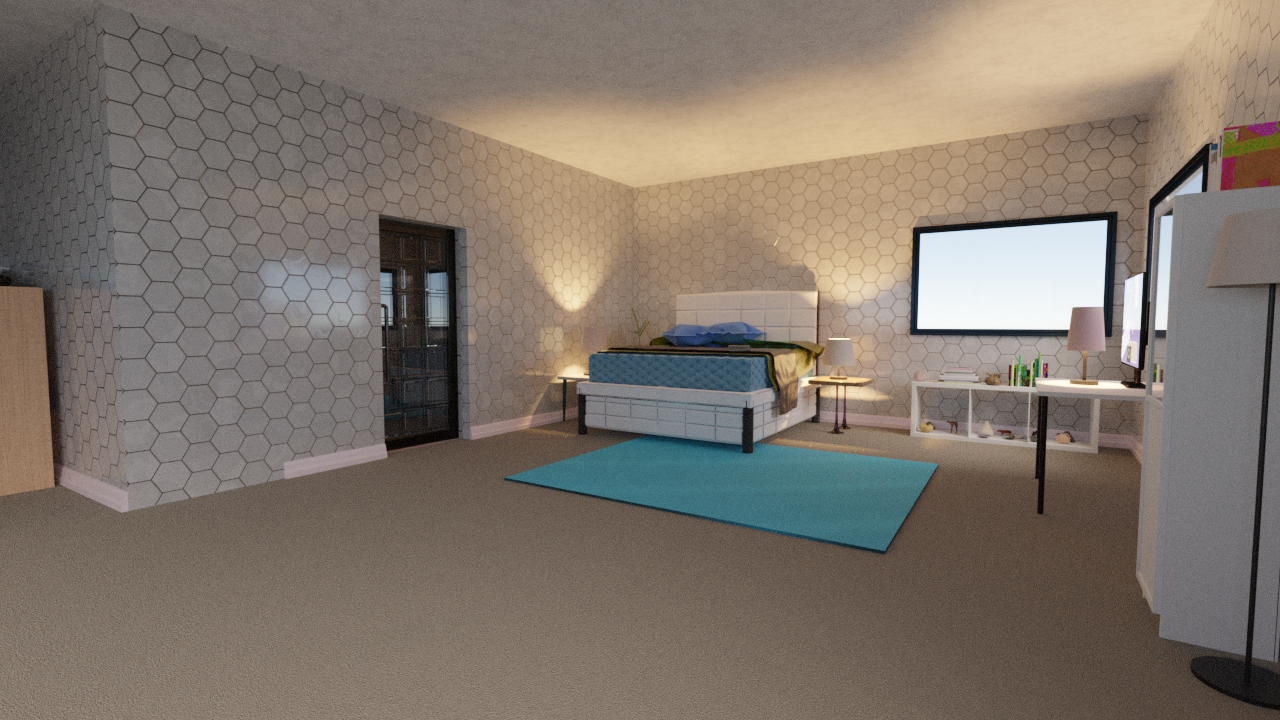}
        \caption{Bedroom}\vspace{4pt}
        \label{fig:indoor_render2}
    \end{subfigure}
    
    \begin{subfigure}[b]{0.49\linewidth}
        \centering
        \includegraphics[width=\textwidth]{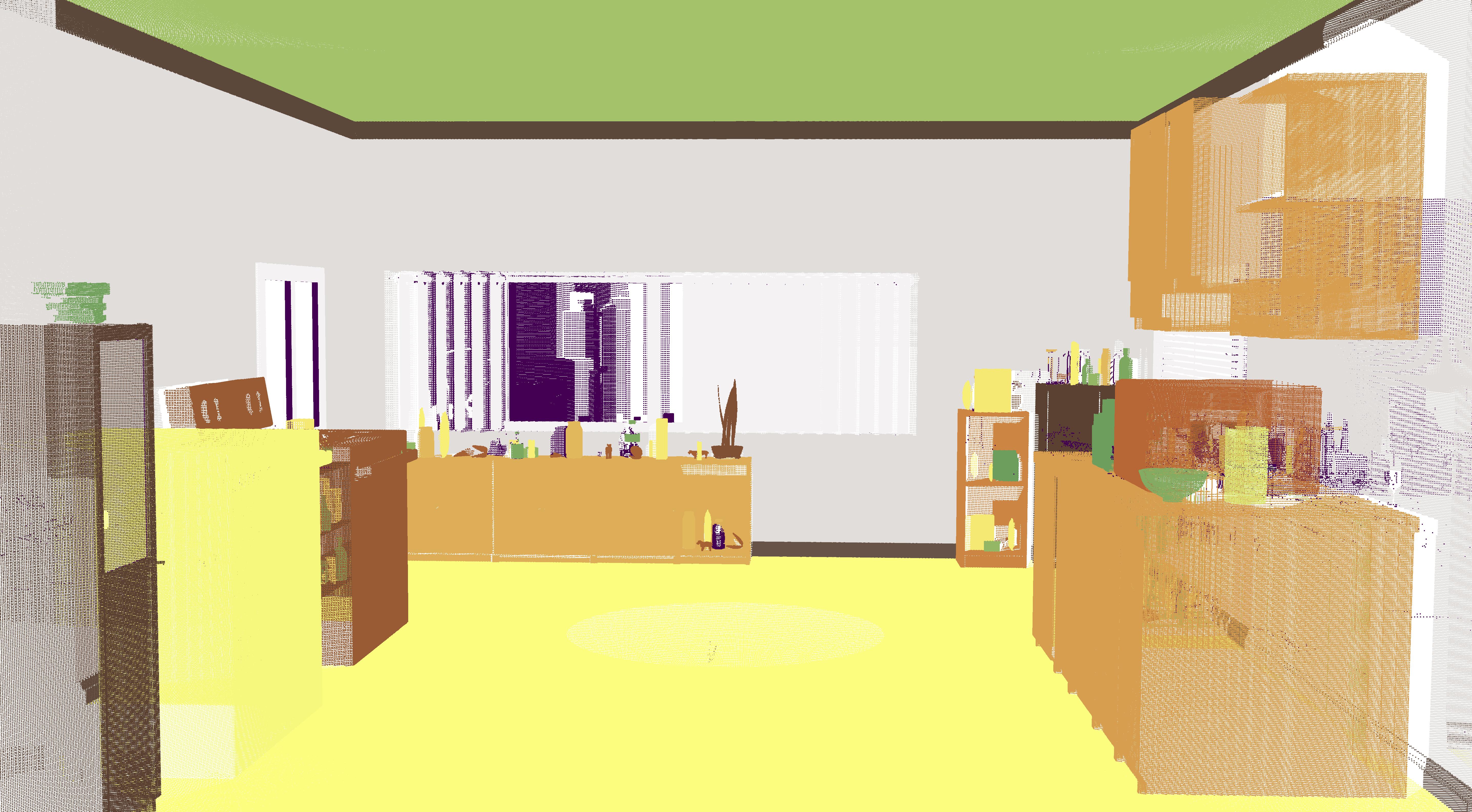} %
        \caption{Kitchen}\vspace{4pt}
        \label{fig:indoor_renderv3}
    \end{subfigure}
    \begin{subfigure}[b]{0.49\linewidth}
        \centering
        \includegraphics[width=\textwidth]{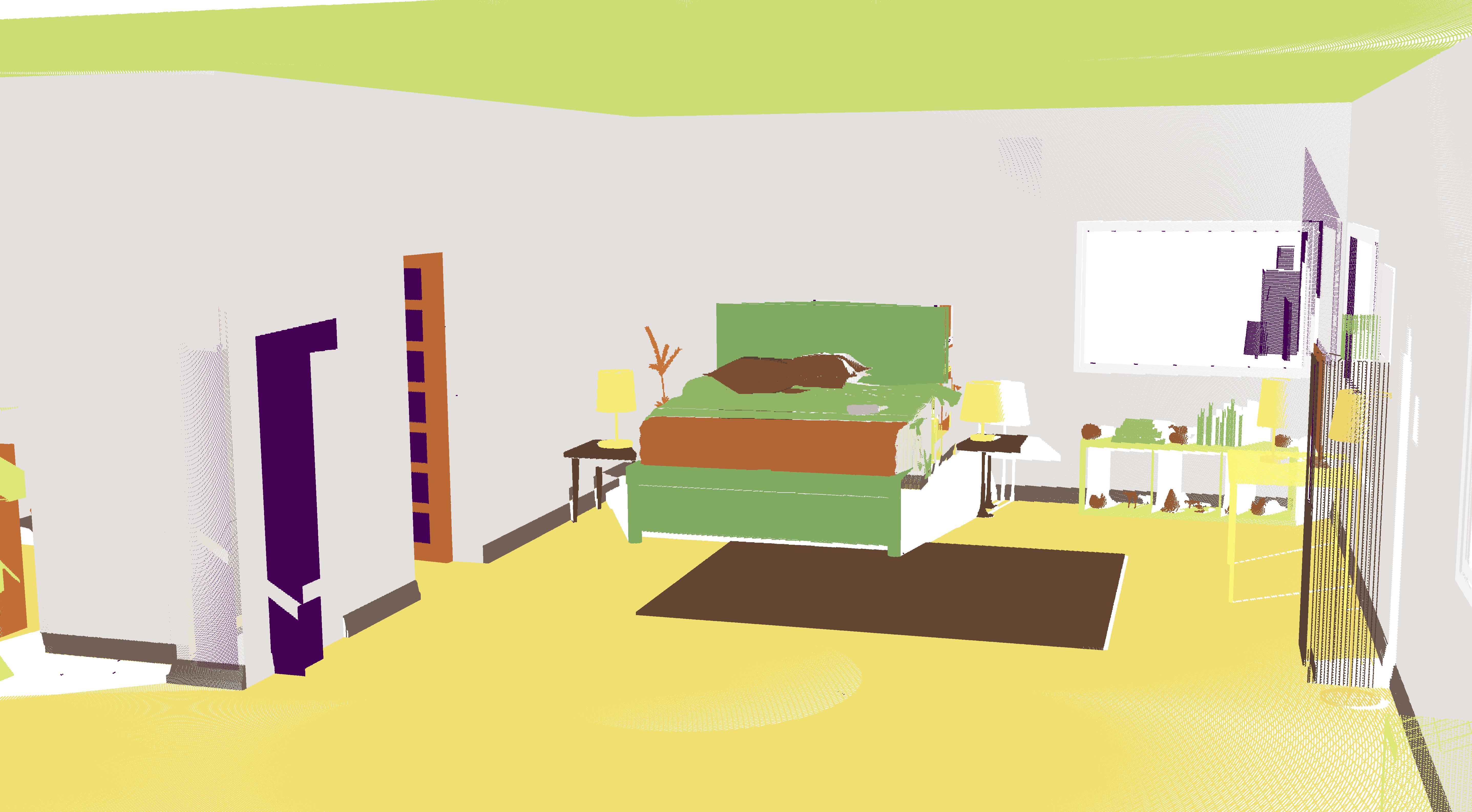}
        \caption{Bedroom}\vspace{4pt}
        \label{fig:indoor_render_v4}
    \end{subfigure}
    
    \caption[Examples of indoor renders of PICS.]{Examples of indoor renders of PICS created using Cycles \cite{cycles_blender_2013} in Blender \cite{blender}. These renders were achieved using different rooms, such as ``bedroom'' and ``kitchen'', containing everyday items (such as microwaves, sinks, towels, \dots). }
    \label{fig:indoor_view_render_by_blender}
    
\end{figure}

        To address the scarcity of labeled indoor point data, we want to generate indoor point clouds.
        We adopt two constraints: 1) assume no existing data is available, 2) no human intervention at any point of the process.
        Compared to SPC~\cite{spc_bim_to_dataset} or BelHouse3D~\cite{raman_kumar_belhouse3d_2024}, we do not rely on existing CAD models of houses.
        Because we want a huge amount of data with variety to train deep models, we cannot rely on human artists for layouts, nor on a limited assets library.
        This motivates the use of fully procedural generation, both for scene layout and individual assets.
        In this work, we rely on Infinigen Indoors~\cite{infinigen2024indoors} to produce 3D scenes of residential housing with a high level of detail, as shown in \insecref{fig:indoor_view_render_by_blender}. %

        We leverage Infinigen Indoors to produce \emph{387 scenes}, that cover more than \emph{\SI{100000}{\square\meter}} of virtual indoor environments.
        Layouts are automatically generated using the built-in rules from Infinigen, and we refer readers to Raistrick et al.~\cite{infinigen2024indoors} for a list of available room types and the constraint-solving layout algorithm.
        Our indoor scenes contain classical room types (\eg bathrooms, bedrooms, kitchens, hallways\dots{}), populated with common household objects (see Appendix B %
        a full list). Scenes are exported in the Blender format, with objects of the same class grouped into collections.%

        \begin{figure}[t]
            \centering
            \begin{subfigure}[t]{0.49\linewidth}
                \centering
                \includegraphics[width=\linewidth]{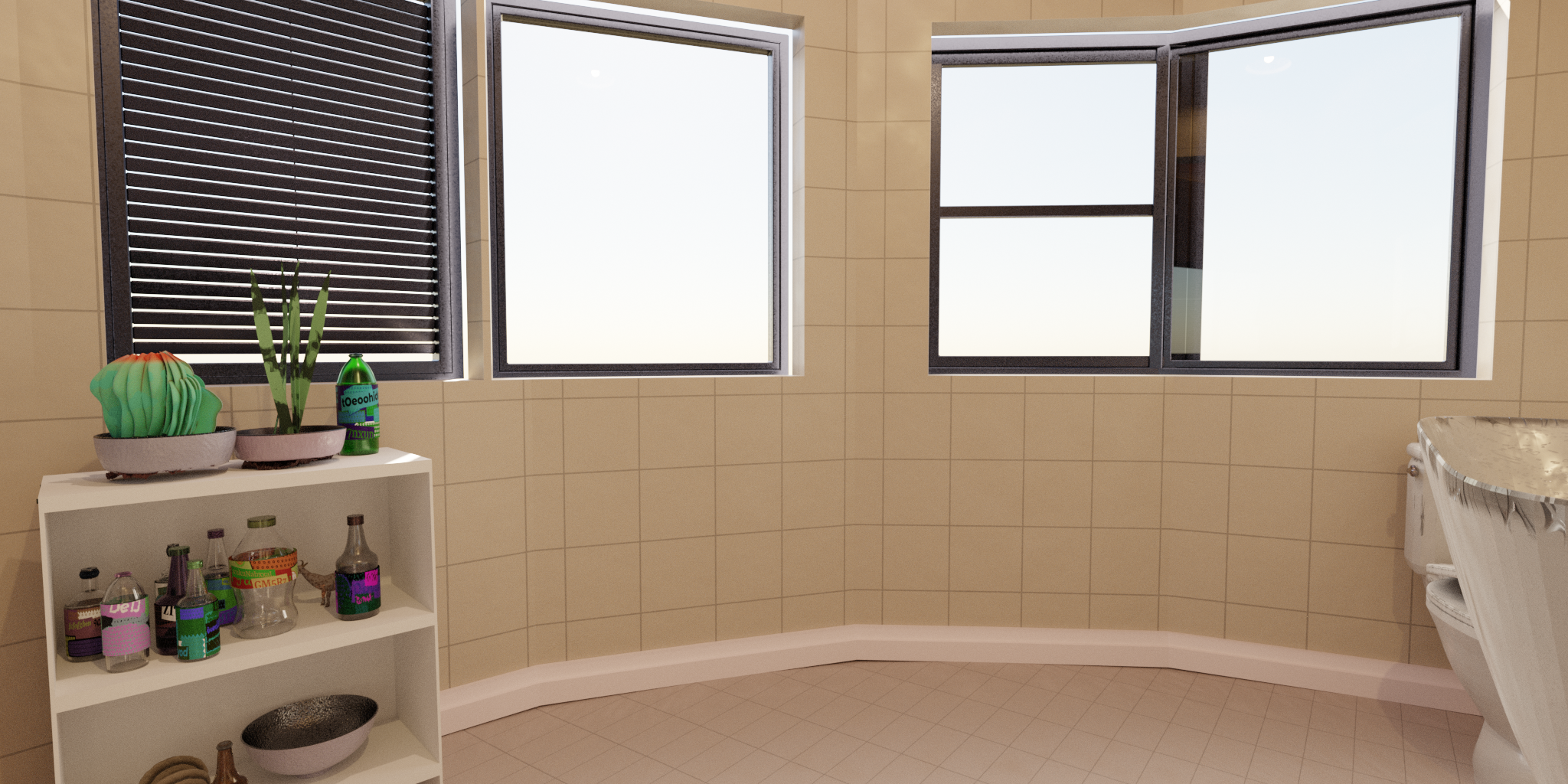}
                \label{fig:8db4101_blender_scene}
            \end{subfigure}
            \hfill
            \begin{subfigure}[t]{0.49\linewidth}
                \centering
                \includegraphics[width=0.9\linewidth]{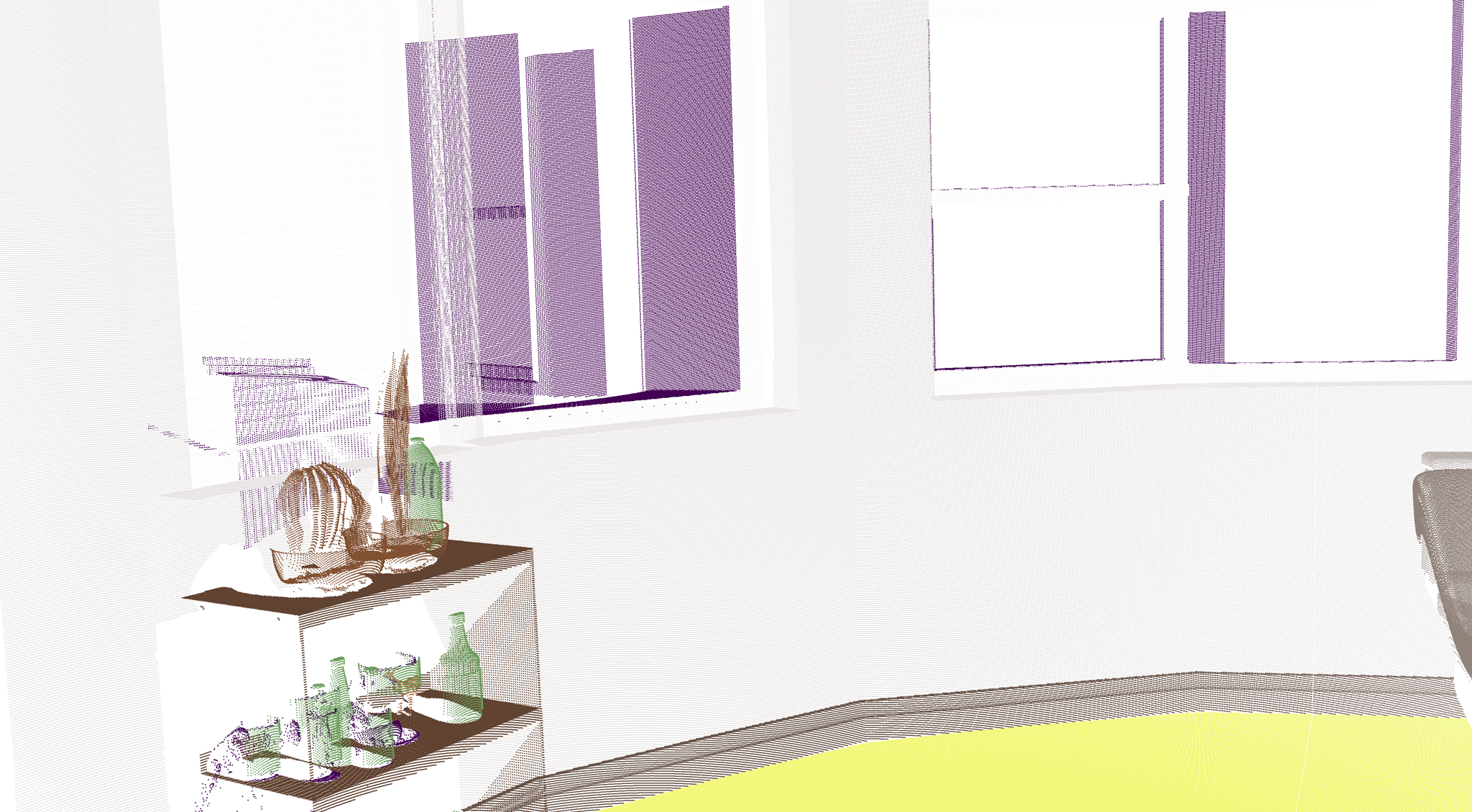}
                \label{fig:8bd4101_point_clouds}
            \end{subfigure}
            \vspace{-1.5em}
            \caption{Blender scene (left) and classified point cloud (right) resulting from our virtual TLS acquisition. The scanning artifacts due to transparent surfaces are colored in purple.}
            \label{fig:scanning_artifacts}
        \end{figure}

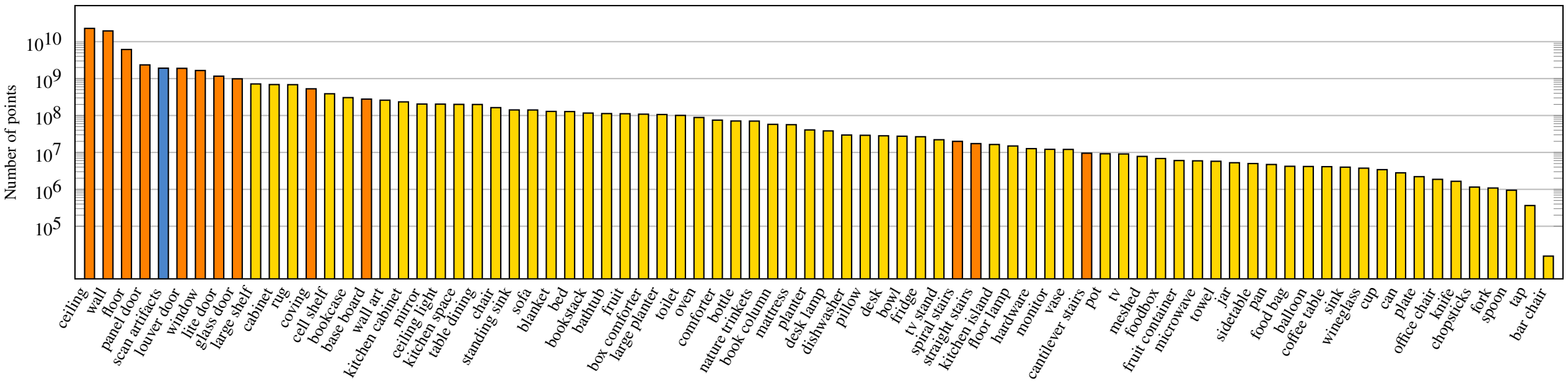
\begin{figure*}
    \centering
    \begin{tikzpicture}
        \begin{axis}[
            ybar,
            ymode=log,
            log origin=infty,
            bar width=3pt,
            bar shift=0pt, %
            height=4.5cm,
            width=\linewidth,
            tickwidth= 0pt,
            ylabel style={yshift=-5pt},
            enlarge x limits=0.01,
            ymajorgrids,
            grid style={draw=gray!50},
            xtick={0,1,2,3,4,5,6,7,8,9,10,11,12,13,14,15,16,17,18,19,20,21,22,23,24,25,26,27,28,29,30,31,32,33,34,35,36,37,38,39,40,41,42,43,44,45,46,47,48,49,50,51,52,53,54,55,56,57,58,59,60,61,62,63,64,65,66,67,68,69,70,71,72,73,74,75,76,77,78,79},
            xticklabels={
                ceiling,wall,floor,panel door,scan artifacts,louver door,window,lite door,glass door,large shelf,cabinet,rug,coving,cell shelf,bookcase,base board,wall art,kitchen cabinet,mirror,ceiling  light,kitchen space,table dining,chair,standing sink,sofa,blanket,bed,bookstack,bathtub,fruit,box comforter,large planter,toilet,oven,comforter,bottle,nature trinkets,book column,mattress,planter,desk lamp,dishwasher,pillow,desk,bowl,fridge,tv stand,spiral stairs,straight stairs,kitchen island,floor lamp,hardware,monitor,vase,cantilever stairs,pot,tv,meshed,foodbox,fruit container,microwave,towel,jar,sidetable,pan,food bag,balloon,coffee table,sink,wineglass,cup,can,plate,office chair,knife,chopsticks,fork,spoon,tap,bar chair
            },
            ytick={10e4,10e5,10e6,10e7,10e8,10e9},
            ylabel={\tiny Number of points},
            yticklabel style={font=\tiny},
            xticklabel style={rotate=60, anchor=east, font=\tiny, align=right},
            legend style={at={(0.76,0.98)}, anchor=north, legend columns=-1},
            ]
            \addplot[fill=orange] coordinates{
                    (0,22907060790)
                    (1,19560314591)
                    (2,6140441037)
                    (3,2350548474)
                    (5,1895934739)
                    (6,1655395071)
                    (7,1163475082)
                    (8,984736208)      %
                    (12,528715679)     %
                    (15,278241369)     %
                    (47,19931338)      %
                    (48,17340309)      %
                    (54,9513809)       %
                };

            \addplot[fill=lightblue] coordinates{
                (4,1914890023)
            };
            
            \addplot [fill=goldenyellow] coordinates{
                 (9,716027665)(10,689200413)(11,684611429)(13,387996364)(14,305245811)(16,259896380)(17,233764560)(18,204371337)(19,203444785)(20,200330143)(21,199003939)(22,163446420)(23,141488967)(24,141067382)(25,129058388)(26,127752200)(27,116390497)(28,112823632)(29,111709384)(30,108598302)(31,106423900)(32,100625129)(33,88330273)(34,74934611)(35,70998324)(36,70599622)(37,57614110)(38,56424680)(39,40679487)(40,38266430)(41,29607496)(42,29106343)(43,28203385)(44,27488908)(45,26595840)(46,22046304)
                 (49,16387819)
                 (50,14940715)(51,12663357)(52,12133528)(53,12067441)
                 (55,9189841)
                 (56,9074064)
                 (57,7798665)(58,6838258)(59,6025378)(60,5915271)(61,5758132)(62,5256265)(63,4998150)(64,4711095)(65,4209095)(66,4161679)(67,4111199)(68,3988721)(69,3745865)(70,3415658)(71,2795965)(72,2203002)(73,1866613)(74,1652805)(75,1151144)(76,1085701)(77,946053)(78,364599)(79,15539)
            };
        \end{axis}
    \end{tikzpicture}
    \vspace*{-0.2cm}
    \caption[Distribution of PICS points across semantic classes.]{Distribution of PICS points across semantic classes. This graph illustrates the distribution of points in PICS resulting from the procedural generation process. Structural elements are shown in \textcolor{orange}{orange}, scanning artifacts in \textcolor{lightblue}{light blue}, and all other classes in \textcolor{goldenyellow}{yellow}.}
    \label{fig:histogram_points_by_class}
\end{figure*}

    \subsection{3D point cloud simulation}\label{sec_methods_3d_pointclouds_raycasting}

        To produce labeled 3D point clouds, we perform virtual TLS scans in the previously generated 3D scenes using BLAINDER~\cite{blainder}.
        
        \paragraph{LiDAR simulation} BLAINDER generates point clouds by raycasting: it focuses on active distance measurement and simulates a time-of-flight (ToF) LiDAR.
        This emulates the natural occlusions and scanning line patterns found in real TLS scans.
        For improved realism, we also enable reflection and refraction.
        This produces ``scanning artifacts'' commonly seen in real point clouds, \ie ``ghost'' points behind windows and mirrors, as shown in \insecref{fig:scanning_artifacts}. These points are automatically tagged and labeled separately. All other points all labeled based on their instance identifier and their object type, based on our 80 different classes. The resulting distribution of points is shown in \insecref{fig:histogram_points_by_class}.
        
\begin{figure}[t]
                \centering
                \includegraphics[trim={6cm, 11cm, 10cm, 25cm}, clip, width=\linewidth]{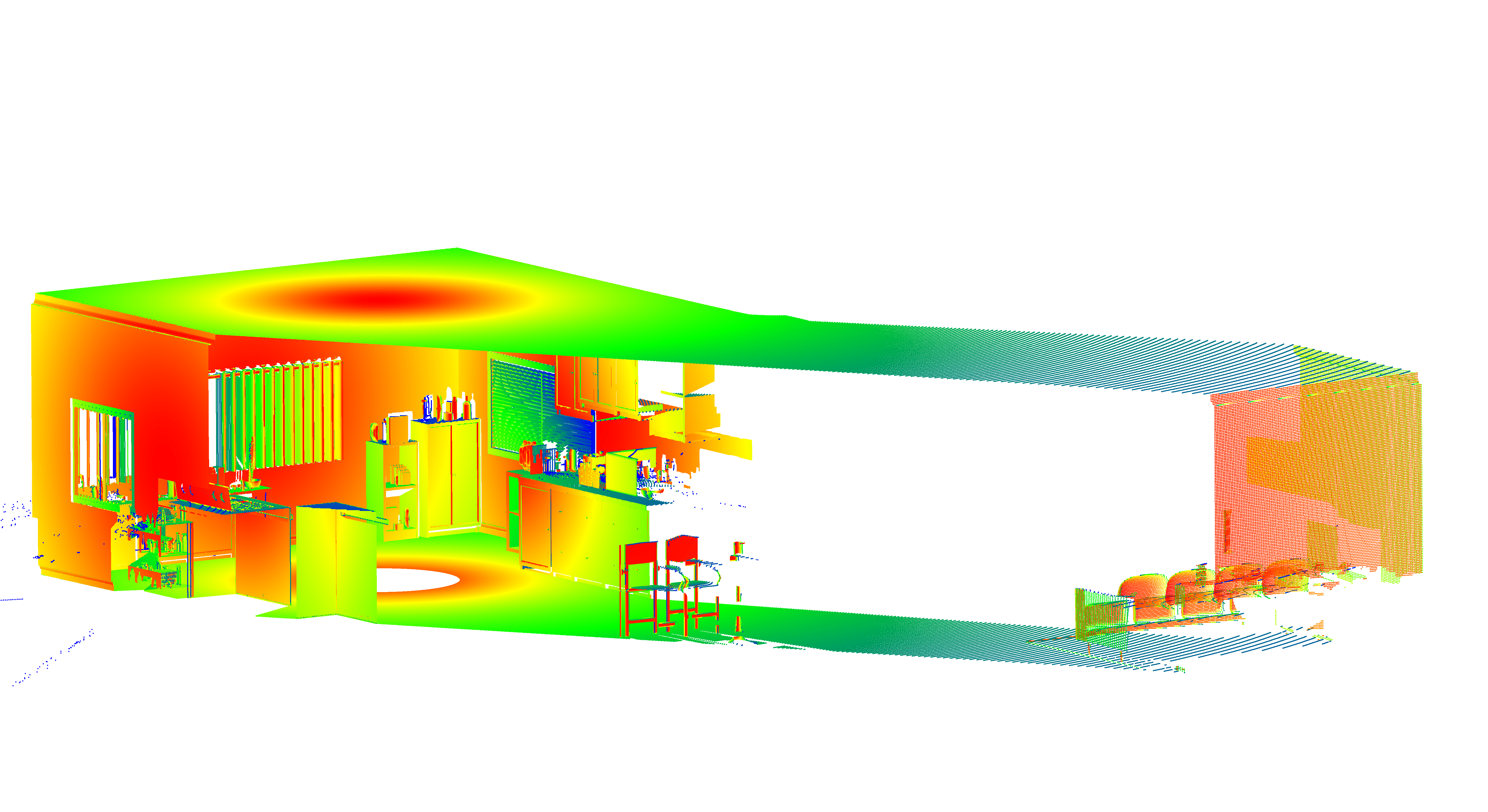}
                \caption{Example point cloud from PICS, color coded by LiDAR intensity. Scan artifacts are in blue.}
                \label{fig:crop_pc_section_with_intensity}
        \end{figure}

        In addition to the XYZ coordinates, BLAINDER also simulates and records LiDAR intensity for each point.
        For ideal surfaces (\ie smooth surfaces, mirrors\dots), the standard reflection law applies.
        In the general case, the Lambertian model has to be considered, which means that the ray is reflected in multiple directions, making reflections harder to simulate.
        BLAINDER estimates intensity using \insecref{eq:intensity_blainder} based on $R$, the Bidirectional Reflectance Distribution Function (BRDF), and the incidence angle, denoted by $\theta$:
        \begin{equation}\label{eq:intensity_blainder}
            I_r = R\cdot I_e\cdot\cos(\theta)
        \end{equation}
        where $I_e$ and $I_r$ respectively denote the emitted and reflected intensities.
        An example of resulting intensity-coded point cloud is shown in \insecref{fig:crop_pc_section_with_intensity}. 
        
        \paragraph{Virtual scanner characteristics}
        We implement in BLAINDER a high-speed 3D TLS scanner based on the characteristics of the Leica RTC360,
        a rotating ToF scanner. %
        We set the field of view (FOV) to $360^{\circ}$ for the horizontal circle and $300^{\circ}$ for the vertical circle. Consequently, our virtual sensor has a blind cone of a $60^{\circ}$ angle below the scanner within which no objects can be scanned.
        We set the resolution to \SI{12}{\milli \meter} at \SI{10}{\meter} with distance range $ \in [\SI{0.5}{\meter}, \SI{130}{\meter}]$.
        While modest compared to real scanners, this still results in very high density point clouds, but alleviates some of the storage and computational load.

    \paragraph{Labeling} Points are labeled automatically based on their class and their instance using raycasting.
    For each point, we extract its 3D coordinates XYZ, its simulated LiDAR intensity, its semantic class and its unique instance identifier.

    \paragraph{PICS dataset}
    In the end, we simulate \emph{\num{7448} virtual scans} with BLAINDER that correspond to the 387 scenes generated by Infinigen, with an average of 19 scans per scene.
    The resulting point clouds cover an area of \SI{104831}{\square \meter} and comprise more than \num{65.7} billion points.
    On average, generating a single 3D scene took an average of 31.5 hours using Infinigen-Indoors.
    Point clouds generation using BLAINDER then took an additional 34 hours on average, although with a significant variance due to the size of the scenes and number of rooms.
    Smaller scenes were generated and simulated on an Intel Cascade Lake 6248 (20 cores -- \SI{2.5}{\giga\hertz}) server with 192GB RAM.
    Larger scenes were processed on a server with 2 Intel Xeon E5-2643 v4 (2$\times$6 cores -- \SI{3.4}{\giga\hertz}) and 192GB RAM.
    The main statistics of the dataset are detailed in \cref{tab:PICS_area}.

    We release the entire PICS\footnote{PICS: \scriptsize\url{https://huggingface.co/datasets/merizetm/PICS}.} dataset under a permissive license for training and reuse. A preview version (TinyPICS) is also available.\footnote{Preview version TinyPICS: \scriptsize\url{https://huggingface.co/datasets/merizetm/TinyPICS}.}
    
    \begin{table}[t]
        \begin{center}
        \caption[Area of PICS]{Statistics of PICS. PICS covers an area of more \emph{\SI{100000}{\square \meter}} through \emph{387} with different sizes. 
        The number of objects does not take into account the structural elements.}
        \label{tab:PICS_area}
        \setlength{\tabcolsep}{4pt}
        \footnotesize
            
        \begin{tabularx}{\linewidth}{lZZZZ>{\columncolor{gray!10!white}}r}
            \toprule
            \textbf{Statistics} &
            \textbf{Min} &
            \textbf{Max} &
            \textbf{Mean} &
            \textbf{Std} &
            \textbf{Total} \\
            \midrule
            \faObjectUngroup~Scene area (\si{\meter\squared})  & 132.4 & 789.8 & 270.9 & 117.6 & \num{104831} \\
            \faCircleONotch~Points per scene ($10^6$) & 65.8 & 531.5 & 169.9 & 81.6 & \num{65700182} \\
            \faCubes~Objects per scene & 279 & \num{1636} & 835 & 300 & \num{5915228} \\
            \faHome~Rooms per scene & 5 & 33 & 11 & 5 & \num{4147} \\
            \bottomrule   
        \end{tabularx}
        \end{center}
    \end{table}

        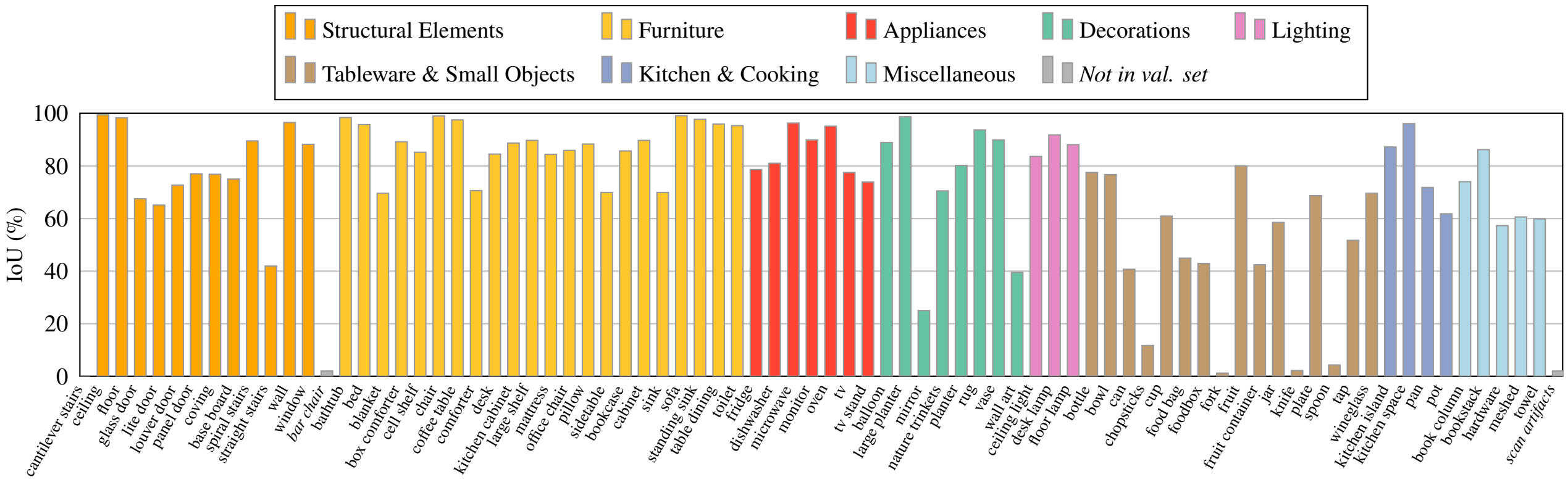
\begin{figure*}[t]
            \begin{tikzpicture}
                \begin{axis}[
                    ybar,
                    enlarge x limits=0.003,   %
                    bar width=3.5pt,             %
                    bar shift=0,
                    height=4.4cm,
                    width=1\linewidth,
                    trim axis left,
                    trim axis right,
                    tickwidth=0pt,
                    ymin=0, ymax=100,
                    ylabel={IoU (\%)},
                    ylabel style={yshift=-5pt, font=\scriptsize},
                    ymajorgrids,
                    grid style={draw=gray!50},
                    xtick={0,1,2,3,4,5,6,7,8,9,10,11,12,13,14,15,16,17,18,19,20,21,22,23,24,25,26,27,28,29,30,31,32,33,34,35,36,37,38,39,40,41,42,43,44,45,46,47,48,49,50,51,52,53,54,55,56,57,58,59,60,61,62,63,64,65,66,67,68,69,70,71,72,73,74,75,76,77,78,79},
                    xticklabels={
                        cantilever stairs,ceiling,floor,glass door,lite door,louver door,panel door,coving,base board,spiral stairs,straight stairs,wall,window,\textit{bar chair},bathtub,bed,blanket,box comforter,cell shelf,chair,coffee table,comforter,desk,kitchen cabinet,large shelf,mattress,office chair,pillow,sidetable,bookcase,cabinet,sink,sofa,standing sink,table dining,toilet,fridge,dishwasher,microwave,monitor,oven,tv,tv stand,balloon,large planter,mirror,nature trinkets,planter,rug,vase,wall art,ceiling light,desk lamp,floor lamp,bottle,bowl,can,chopsticks,cup,food bag,foodbox,fork,fruit,fruit container,jar,knife,plate,spoon,tap,wineglass,kitchen island,kitchen space,pan,pot,book column,bookstack,hardware,meshed,towel,\textit{scan artifacts}
                    },
                    yticklabel style={font=\scriptsize},
                    xticklabel style={rotate=60, anchor=east, font=\tiny, align=right},
                    legend style={at={(0.5,1.05)}, anchor=south, legend columns=5, font=\scriptsize,
                                  /tikz/every even column/.append style={column sep=6pt},
                                  row sep=2pt},
                    legend cell align={left},
                ]
                \addplot+[fill=colStruct, draw=black!40] coordinates {
                    (0,0.0)(1,99.4)(2,98.3)(3,67.5)(4,65.1)(5,72.7)(6,77.0)(7,76.8)
                    (8,75.0)(9,89.5)(10,41.9)(11,96.5)(12,88.2)
                };
                \addlegendentry{Structural Elements}
                \addplot+[fill=colFurn, draw=black!40] coordinates {
                    (14,98.4)(15,95.7)(16,69.6)(17,89.2)(18,85.2)(19,99.0)(20,97.5)
                    (21,70.6)(22,84.5)(23,88.7)(24,89.7)(25,84.4)(26,85.9)(27,88.3)
                    (28,69.9)(29,85.7)(30,89.7)(31,69.9)(32,99.1)(33,97.7)(34,95.9)(35,95.3)
                };
                \addlegendentry{Furniture}
                \addplot+[fill=colAppl, draw=black!40] coordinates {
                    (36,78.6)(37,81.0)(38,96.3)(39,89.9)(40,95.1)(41,77.5)(42,73.9)
                };
                \addlegendentry{Appliances}
                \addplot+[fill=colDecor, draw=black!40] coordinates {
                    (43,88.9)(44,98.7)(45,25.0)(46,70.5)(47,80.2)(48,93.7)(49,89.9)(50,39.5)
                };
                \addlegendentry{Decorations}
                \addplot+[fill=colLight, draw=black!40] coordinates {
                    (51,83.6)(52,91.8)(53,88.1)
                };
                \addlegendentry{Lighting}
                \addplot+[fill=colTable, draw=black!40] coordinates {
                    (54,77.5)(55,76.7)(56,40.7)(57,11.7)(58,60.9)(59,44.9)(60,42.9)
                    (61,1.2)(62,80.0)(63,42.4)(64,58.5)(65,2.2)(66,68.7)(67,4.3)
                    (68,51.7)(69,69.6)
                };
                \addlegendentry{Tableware \& Small Objects}
                \addplot+[fill=colKitchen, draw=black!40] coordinates {
                    (70,87.2)(71,96.1)(72,71.8)(73,61.8)
                };
                \addlegendentry{Kitchen \& Cooking}
                \addplot+[fill=colMisc, draw=black!40] coordinates {
                    (74,74.0)(75,86.2)(76,57.3)(77,60.6)(78,59.9)
                };
                \addlegendentry{Miscellaneous}
                \addplot+[fill=colNA, draw=black!40] coordinates {
                    (13,2)(79,2)
                };
                \addlegendentry{\textit{Not in val. set}}
                \end{axis}
            \end{tikzpicture}
            \caption{Semantic segmentation metrics on the PICS validation set for the baseline SPT model, colored by object category. Mean intersection over union over all classes is 73.2\%.}
            \label{fig:pics_val_iou}
        \end{figure*}

\section{Pretraining experimental results}
\label{sec:experiments}

    To assess the usefulness of our synthetic dataset for downstream tasks, we evaluate whether pretraining on PICS transfers effectively for semantic segmentation of indoor point clouds.
    We benchmark Superpoint Transformer (SPT)~\cite{Robert_2023_ICCV} on three indoor point cloud semantic segmentation datasets
    : S3DIS~\cite{armeni_3d_2016}, INLUT3D~\cite{walczak_inlut3d_2024} and 3DSES~\cite{merizette_3dses_2025}.
    We compare results obtained by fine-tuning a model pretrained on PICS against models trained from scratch, and models pretrained on the real dataset ScanNet~\cite{Dai_2017_CVPR}.

    \subsection{Experimental setup}

        \paragraph{Baseline architecture} PICS is the largest and densest synthetic point cloud dataset (cf. \cref{tab:existing_datasets_synthetic3d}). Although representative of indoors TLS datasets, this restricts candidate deep architectures to efficient ones.
        For this reason, we target Superpoint Transformer (SPT)~\cite{Robert_2023_ICCV} and LitePT~\cite{Lite_PT_Yue_2026_CVPR}, two efficient semantic segmentation models from the state of the art.
        We select the hyperparameters based on the original implementations.
        For brievity, we report here results using SPT, see Appendix D for additional results with LitePT, including results in a low-label regime.
        
        \paragraph{Target datasets} We choose three datasets designed to benchmark semantic segmentation models on indoor point clouds.
        First, we select the commonly used S3DIS~\cite{armeni_3d_2016} dataset.
        Although acquired using photogrammetry, S3DIS is popular in the literature. It is comprised of 270 point clouds from 6 areas (offices, classes, open spaces, etc.), labeled in 12 semantic classes (7 structural classes and 5 furniture classes). We use the 6-fold cross-validation protocol from~\cite{Robert_2023_ICCV} for more robust evaluation.
        We add two more recent TLS datasets: INLUT3D~\cite{walczak_inlut3d_2024} and 3DSES~\cite{merizette_3dses_2025}.
        INLUT3D is comprised of 321 point clouds from the  Lodz University of Technology, covering similar environments to S3DIS (offices, halls, restrooms, etc.).
        It contains more than \num{3.5} billion points labeled in 18 classes.
        Finally, we use 3DSES Silver, comprised of 30 with \num{216} million points annotated in 12 classes. As such, it is the highest density dataset, but also covers the smallest area. As for the others, it covers office spaces, hallways and restrooms.
        For INLUT3D and 3DSES, all metrics are reported averaged across 3 independent runs.
        Segmentation performance is evaluated through mean Intersection over Union (mIoU) for all datasets.

        \paragraph{Pretraining setup} First, we pretrain two supervised models: SPT-SN, trained on ScanNet, and SPT-PICS, trained on our synthetic PICS dataset.
        Then, for each dataset $\mathcal{D}$, we compare three models: i) SPT trained from scratch on $\mathcal{D}$, \ie with a random initialization, ii) SPT-SN fine-tuned on $\mathcal{D}$, and iii) SPT-PICS fine-tuned on $\mathcal{D}$.
        This allows us to assess whether pretraining improves downstream performance and/or model convergence. For fine-tuning, we replace the segmentation head and initialize the backbone with pre-trained weights from PICS or ScanNet. We fine-tune the entire model, as it was shown to perform better than linear probing for 3D semantic segmentation~\cite{wu2025sonata}.

\begin{table*}[t]
    \centering
    \caption{
    Semantic segmentation results on 3DSES (\textit{fixed-budget}),
    averaged over 3 runs. PICS pretraining outperforms both scratch and ScanNet initialization across most classes.
    }
    \renewcommand{\tableclasslabel}[1]{\scriptsize{#1}}
    \setlength\tabcolsep{2pt}
    \begin{tabularx}{\linewidth}{lYYYYcYYYYYYYY}
    \toprule
            
            Model & 
            \tableclasslabel{clutter} & \tableclasslabel{column} & \tableclasslabel{covering} & \tableclasslabel{door} & \tableclasslabel{exit sign} & \tableclasslabel{heater} & \tableclasslabel{lamp} & \tableclasslabel{railing} & \tableclasslabel{slab} & \tableclasslabel{stair} & \tableclasslabel{wall} & \tableclasslabel{window} & 
            {\small mIoU} \\
            
            \midrule
            
            SPT
            & 75.6
            & 78.4
            & 97.0
            & 70.8
            & 2.7
            & 71.2
            & 46.3
            & 18.8
            & 92.0
            & 29.5
            & 88.2
            & 36.4
            & 58.9 \\

            SPT-SN %
            & \textbf{91.8}
            & 85.5
            & \textbf{97.3}
            & 83.6
            & 39.0
            & \textbf{83.3}
            & \textbf{60.7}
            & 34.1
            & \textbf{95.2}
            & 60.0
            & 93.5
            & 52.1
            & 73.1 \\
            
            SPT-PICS %
            & 91.6
            & \textbf{87.1}
            & 95.8
            & \textbf{84.8}
            & \textbf{78.5}
            & 82.1
            & 42.9
            & \textbf{35.3}
            & 95.0
            & \textbf{80.7}
            & \textbf{93.9}
            & \textbf{54.1}
            & \textbf{76.8} \\
            \bottomrule
            
        \end{tabularx}
        \label{tab:3dses_main}
\end{table*}

\begin{table*}[t]
\centering
\caption{
Semantic segmentation results on INLUT3D (\textit{fixed-budget}),
averaged over 3 runs. PICS pretraining outperforms both random and ScanNet initialization across most classes.
}
\renewcommand{\tableclasslabel}[1]{\scriptsize{#1}}
\resizebox{\textwidth}{!}{
\begin{tabular}{lcccccccccccccccccccc}
\toprule

Model
& \tableclasslabel{Ceiling}
& \tableclasslabel{Chair}
& \tableclasslabel{Column}
& \tableclasslabel{Device}
& \tableclasslabel{Dish}
& \tableclasslabel{Door}
& \tableclasslabel{Floor}
& \tableclasslabel{Lighting}
& \tableclasslabel{Other}
& \tableclasslabel{Plant}
& \tableclasslabel{Radiator}
& \tableclasslabel{Sofa}
& \tableclasslabel{Stairs}
& \tableclasslabel{Storage}
& \tableclasslabel{Table}
& \tableclasslabel{Wall}
& \tableclasslabel{Wallmounted}
& \tableclasslabel{Window}
& mIoU \\

\midrule

SPT & 91.6 & 63.3 & 70.3 & 26.6 & 8.9 & 60.7 & 93.4 & 74.5 & 33.3 & 20.1 & 55.9 & 26.0 & 37.0 & 61.3 & 64.8 & 79.5 & 35.9 & 50.3 & 53.0 \\

SPT-SN & 91.8 & 68.4 & 70.2 & \textbf{30.9} & 11.2 & 69.8 & 93.7 & 72.9 & 45.1 & 33.8 & \textbf{69.6} & 30.5 & \textbf{44.8} & 76.9 & \textbf{76.4} & 83.7 & 44.8 & \textbf{66.8} & 60.1 \\

SPT-PICS & \textbf{92.7} & \textbf{69.4} & \textbf{79.0} & 30.8 & \textbf{12.0} & \textbf{74.2} & \textbf{94.1} & \textbf{77.9} & \textbf{45.9} & \textbf{48.6} & 67.6 & \textbf{51.8} & 44.2 & \textbf{82.8} & 74.6 & \textbf{85.4} & \textbf{46.8} & 66.6 & \textbf{63.6} \\

\bottomrule
\end{tabular}
}
\label{tab:inlut3d_main}
\end{table*}

            \begin{table}[t]
    \centering
    \caption{
        S3DIS semantic segmentation results over 6-fold cross-validation (\textit{fixed-budget}).
        }
        \setlength{\tabcolsep}{3pt}
        \footnotesize
        \begin{tabularx}{\linewidth}{lYYYYYYc}
        \toprule
        Model & Area 1 & Area 2 & Area 3 & Area 4 & Area 5 & Area 6 & 6-fold mIoU \\
        \midrule
            
        SPT
         & 71.2 & 51.0 & 71.5 & 57.6 & 59.6 & 75.8 & 64.5 \\

        SPT-SN
        & \textbf{74.5} & 56.8 & \textbf{73.3} & 63.5 & 61.8 & 79.2 & 68.2 \\

        SPT-PICS
         & 74.4 & \textbf{61.4} & 72.8 & \textbf{64.3} & 61.4 & 79.2 & \textbf{68.9} \\
    
    \bottomrule
    \end{tabularx}
    \label{tab:s3dis_main}
\end{table}

    \subsection{Implementation details}
        We detail here the main hyperparameters for the pretraining and fine-tuning stages. See Appendix C %
        for more details on point cloud preprocessing and SPT configuration.

        \paragraph{Pretraining hyperparameters} We pretrain the models for semantic segmentation, using SPT's weighted cross-entropy loss for partition level 1, and Kullback-Leibler for all levels above.
        On PICS, we pretrain SPT using the AdamW optimizer with a learning rate \num{0.01}, and a weight decay of \num{0.01}.
        We adopt the same \num{0.1} scaling factor for the learning of the attention modules as in the original implementation.
        SPT-PICS is trained on PICS for 200 epochs, including a 20-epoch warmup.
        We select the checkpoints based on validation performance on a held-out set, using ScanNet val set and splitting PICS using $80\%$ of the scenes for the training and $20\%$ for validation. %
        Models are pretrained either at \SI{2}{\centi\meter} or \SI{3}{\centi\meter} depending on the downstream dataset, \ie \SI{3}{\centi\meter} for S3DIS and \SI{2}{\centi\meter} for INLUT3D and 3DSES.
        The only exception is ScanNet, for which we found that the model pretrained at \SI{2}{\centi\meter} transfers better to S3DIS than the one pretrained at \SI{3}{\centi\meter} (see Appendix C for details).
        We ignore the loss on points labeled as scanning artifacts classes.
        We report in Appendix C %
        the performances of these models on the pre-training dataset, \eg  per-class IoU on the PICS dataset.
        On ScanNet, we use the same optimization setup, however the pretraining runs for 100 epochs with a 2-epochs warmup, as specified in the official configuration.
        All models are trained on an NVIDIA V100-32G. %

         \paragraph{Finetuning setup} All finetuning experiments use AdamW. We perform two sets of experiments using \emph{fixed-budget} or \emph{extended} training.
         
         For S3DIS in the fixed-budget regime, all models -- either trained from scratch or fine-tuned -- are trained for \emph{400 epochs} with a learning rate of \num{0.01}, weight decay of \num{0.001}, Transformer scale of \num{0.5}.
         For extended training, we use the original hyperparameters from SPT
         and train \emph{for up to 2000 epochs}, selecting the best validation checkpoint.
         This setup improves the performance for models trained from scratch, which converge slower.
         
         For 3DSES and INLUT3D, the fixed-budget regime trains for 100 epochs with a learning rate of \num{0.01}, weight decay of \num{1e-4}, Transformer scale of \num{0.1}. The extended training lasts \num{1000} epochs using a learning rate of \num{0.01}, weight decay of \num{1e-2}, Transformer scale of \num{0.1}, a configuration tuned for training models from scratch. %

        \subsection{Results on PICS}

        As a reference point, we report in \cref{fig:pics_val_iou} first semantic segmentation metrics on the PICS validation set obtained using SPT.
        The mean Intersection over Union (mIoU) is 73.2\%, showing that PICS is a decent challenge even for state of the art models.
        In particular, while structural elements (walls, floors, ceilings) and larger objects (sofas, chairs, tables) are well-segmented, with IoU over 90\%, small objects are especially troublesome.
        While not our primary goal, this shows that PICS has potential as a benchmark, in addition to its main role as a pretraining dataset.
        More detailed results, including qualitative examples, are available in Appendix B.

        \subsection{Fine-tuning results}

            We report in \insecref{tab:3dses_main} the performance of fine-tuned SPT on 3DSES.
            First, SPT-PICS, \ie SuperPointTransformer fine-tuned from PICS-pretrained weights, surpasses SPT trained from scratch by a large margin of $17.9\%$ in mIoU.
            Second, SPT-PICS also outperforms SPT-SN, its counterpart fine-tuned from ScanNet-pretrained weights, by a significant margin of $3.7\%$ in mIoU.
            This shows that pretraining is extremely beneficial on smaller datasets, such as 3DSES.
            These improvements are particularly pronounced on specialized classes that are less represented in the target dataset, such as ``exit signs'' ($+75.8$ IoU).

\begin{figure}[t]
                \centering
                \begin{subfigure}[b]{0.495\linewidth}
                    \centering
                    \includegraphics[width=\linewidth]{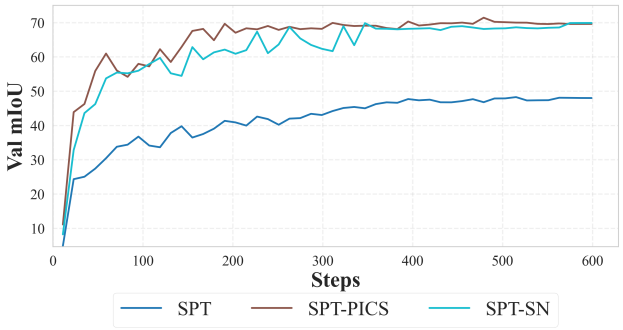}
                    \caption{3DSES}
                    
                    \label{fig:3dses_val_miou}
                \end{subfigure}
                \hfill
                \begin{subfigure}[b]{0.495\linewidth}
                    \centering
                    \includegraphics[width=\linewidth]{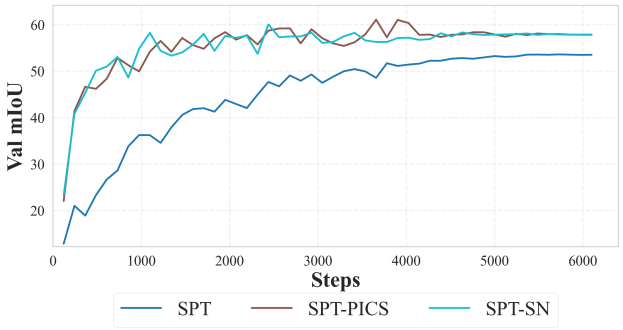}
                    \caption{INLUT3D}
                    \label{fig:inlut_val_miou}
                \end{subfigure}
                \caption{Validation mIoU on the 3DSES (\cref{fig:3dses_val_miou}) and INLUT3D (\cref{fig:inlut_val_miou}) datasets. Pretraining SPT on PICS or ScanNet leads to a stronger starting point and faster convergence. Pretraining on the synthetic PICS dataset yields an initialization comparable or better to that obtained with the real-world ScanNet dataset.}
                \label{fig:validation_miou}
            \end{figure}

            We observe in \insecref{tab:inlut3d_main} similar results on the INLUT3D dataset:
            PICS pretraining achieves $63.6$ mIoU, surpassing both the randomly initialized SPT baseline ($+10.6$ mIoU) and ScanNet-pretrained SPT model ($+3.5$mIoU). The largest improvement are concentrated in furniture classes such as ``Plant'' ($+28.5$), ``Sofa''  ($+25.8$), and ``Storage'' ($+21.5$), while structural elements that easier to discriminate are well-segmented overall.
            Compared to the ScanNet pretrainede model, SPT-PICS improves the most the accuracy on the ``Sofa'' ($+21.3$) and ``Plant'' ($+14.8$) classes. %
            \cref{fig:validation_miou} further shows that pretraining SPT provides a better initialization, leading to faster convergence during fine-tuning. Moreover, the results demonstrate that PICS is an effective pretraining dataset, achieving performance comparable to pretraining on ScanNet.

            Finally, we report in \cref{tab:s3dis_main} the segmentation metrics of the different fine-tuned SPT models on S3DIS in the \emph{fixed-budget} regime.
            We observe that PICS pretraining makes for a strong initialization for S3DIS, achieving on-par or better IoU on the six areas, with a $+0.5$ mIoU increase on average compared to the ScanNet pretrained model, and a large margin of $+5.4$ mIoU compared to a randomly initialized model.
            
            This shows that PICS is a strong contender as a pretraining dataset for downstream semantic segmentation tasks of 3D indoor point clouds.
            It is especially impressive that it manages to transfer on-par or better than ScanNet on our three downstream datasets, despite being entirely synthetic.%

        \subsection{Effect of training time}
            
            \begin{table}[t]
                \begin{subtable}[t]{.49\textwidth}
                                \centering
            \caption{
            SPT semantic segmentation metrics on S3DIS (6-fold).
            }
            \begin{tabularx}{\textwidth}{lYY}
            \toprule
            Init. & Training & mIoU \\
            \midrule
            
            Random
            & fixed budget
            & 64.5 \\

            ScanNet
            & fixed budget
            & 68.2 \\

            PICS
            & fixed budget
            & \textbf{68.9} \\

            \midrule

            Random
            & extended
            & 69.9 \\
            
            ScanNet
            & extended
            & \textbf{70.5} \\

            PICS
            & extended
            & \textbf{70.5} \\

            \bottomrule
            
            \end{tabularx}
            \label{tab:optimization_scaling}
        
                \end{subtable}%
                \hfill
                \begin{subtable}[t]{.49\textwidth}
                    
        \centering
        \caption{
        SPT semantic segmentation metrics on 3DSES (3 runs).
        }
        \begin{tabularx}{\textwidth}{lYcY}
        \toprule
        Init. & Training & mIoU & Relative Gain \\
        \midrule
        
        Random
        & fixed budget
        & 58.9
        & -- \\
        
        ScanNet
        & fixed budget
        & 73.1
        & +14.2 \\
        
        PICS
        & fixed budget
        & \textbf{76.8}
        & \textbf{+17.9} \\
        
        \midrule
        Random
        & extended
        & 71.7
        & -- \\

        ScanNet
        & extended
        & 77.3
        & +5.6 \\
        
        PICS
        & extended
        & \textbf{77.8}
        & \textbf{+6.1} \\

        \bottomrule
        \end{tabularx}
        \label{tab:3dses_compute}

                \end{subtable}
                \caption{Pretraining SPT on PICS outperforms training from scratch and on ScanNet on both the larger S3DIS and smaller 3DSES datasets.}
                \vspace{-1em}
            \end{table}
            
            We detail in \cref{tab:optimization_scaling} additional results on S3DIS 6-fold when training SPT for additional epochs, \ie \textit{extended} setting.
            Training up to 2000 epochs allows the SPT model trained from scratch to nearly close the gap with the pretrained models.
            Indeed, in this configuration, both pretrained models SPT-SN and SPT-PICS perform on-par at \num{70.5} mIoU, with the randomly initialized SPT slightly behind at \num{69.9} mIoU.
           
            We observe similar trends on 3DSES, as shown in \cref{tab:3dses_compute}.
            On this smaller dataset, SPT trained from scratch significantly benefits from an extensive training budget, gaining $+12.8$ mIoU. However, even with this increased budget, its performance does not reach the $77.8$ mIoU achieved by additional fine-tuning of our pretrained SPT-PICS.
            As illustrated by the validation curves reported in \cref{fig:validation_miou}, this shows that pretraining potentially allows SPT to learn faster on downstream tasks, cutting down on training costs.

\section{Conclusion}

    This work presents PICS, a large-scale synthetic dataset for \emph{Indoor Point Cloud Segmentation}. Covering an area exceeding \SI{100000}{\meter\squared} and labeled for 80 semantic classes, PICS is the largest synthetic dataset for indoor point clouds segmentation. To generate scenes with a high level of detail without manual annotation or artist intervention, PICS benefits from procedural generation. To match the acquisition characteristics (\eg occlusions, density) of real indoor scans, we simulate a virtual TLS sensors. We leverage PICS as a pretraining source across three downstream datasets. Our results show that PICS pretraining consistently outperforms both ScanNet pretraining and training from scratch, with the largest gains on small TLS-based datasets (3DSES, INLUT3D). Beyond accuracy, pretraining achieves competitive performance in roughly $10\times$ fewer fine-tuning epochs. We hope the release of PICS %
    will help push the boundaries of small object segmentation in complex indoor scenes.

	\section{Acknowledgments}
	This work was granted access to the HPC resources of IDRIS under the allocations AD011013970R2, AD011013970R3 and AD011016116 made by GENCI.

{
    \small
    \bibliographystyle{ieeenat_fullname}
    \bibliography{main}
}

\clearpage
\appendix

\twocolumn[{%
	\begin{center}
		{\LARGE\bfseries PICS: a billion-scale 3D point cloud dataset of synthetic indoor environments\par}
		\vspace{0.3em}
		{\large Supplementary Material\par}
		\vspace{1.5em}
	\end{center}
}]

\section{Existing indoor synthetic datasets}\label{sec_appendix_exisiting_indoor_synthetic_dataset}

We detail in \cref{tab:synthetic_indoor_2d} relevant synthetic datasets from the literature that use virtual indoor environments. Most of these datasets have been used to create synthetic 2D semantic segmentation image/ground truth pairs, but some recent examples provide 3D point clouds.

There are three main limitations to these existing datasets:
\begin{enumerate}
    \item Availability of assets: several datasets use environments and objects that have been modeled by professionals and are under commercial licenses (SceneNet~\cite{InteriorNet18}, Structured3D~\cite{vedaldi_structured3d_2020}, Hypersim~\cite{roberts_hypersim_2021}, HSSD-200~\cite{khanna2023hssd}). This is inconvenient as this limits the scale of the dataset, but also their reusability by the community for other purposes. For example, Hypersim does not provide 3D point clouds, and it is not possible to simulate them because the original 3D scenes are under paid license.
    \item Dependence on manual modeling: several of these datasets use 3D environments that have been designed by professional artists. While this ensures high quality models, this also limits the number of scenes that are available.
    \item Dependence on real scans: finally, some of these datasets use real-world scans that are filled with synthetic objects. As previously, this ensures that the generated point clouds are ``realistic'', but also limits the number of scenes that can be produced.
\end{enumerate}

\begin{table*}[!htb]
\caption[Overview of synthetic datasets of indoor environments from the literature.]{Overview of synthetic datasets of indoor environments from the literature. These datasets encompass a variety of object categories and were produced using various methods, including optimization algorithms, artistic layouts and procedural rules. %
}
    \label{tab:synthetic_indoor_2d}
    
    \setlength{\tabcolsep}{6pt}
    \begin{tabularx}{\linewidth}{lYYcYcccc}%
        \toprule
        \textbf{Name} & %
        \textbf{Classes} &
        \textbf{Scenes} & 
        \textbf{Free Assets} &
        \textbf{R/S} &
        \textbf{Simulator} \\ %
        \midrule
        SceneNet \tiny\cite{Handa2016SceneNetAA} %
        & 255 & NA & \cmark & S & Optimizer \\ %
        InteriorNet \tiny\cite{InteriorNet18} %
        & 158 & NA & \xmark & S & Artists layouts \\%
        Replica \tiny\cite{replica19arxiv} %
        & 88 & 18 & \cmark & R & Real-world scans \\ %
        Structured3D \tiny \cite{vedaldi_structured3d_2020}  %
        & 40 & 3500 & \xmark & S & Artist layouts \\ %
        OpenRooms\tiny\cite{Li_2021_CVPR} %
        & 44 & NA & \cmark & R & Real-world scans \\ %
        Hypersim \tiny\cite{roberts_hypersim_2021}  %
        & 19 & 461 & \xmark & S & Artist layouts \\ %
        3D-Front \tiny\cite{3dfront_2021} %
        & 31 & NA & \cmark & S & Artist layouts \\ %
        ProcTHOR-10K \tiny\cite{deitke_2022}  %
        & 108 & 10K & \cmark & S & Procedural rules \\ %
        HSSD-200 \tiny\cite{khanna2023hssd} %
        & 28 & 211 & \xmark & S & Artist layouts \\ %
        Aria Synthetic Environments \tiny \cite{Scene_script_aria_dataset} %
        & NA & 100K & \cmark & S & Procedural Rules \\ %
        SpatialGen \tiny\cite{SpatialGen} %
        & NA & 12328 & NA & S & Artist layouts \\
        \bottomrule   
    \end{tabularx}
    \medskip
    {\footnotesize NA: information Not Available.\\
    R/S: based on real data/synthetic data only.\\%
    }
\end{table*}

\section{Implementation details}\label{sec_implementation_details}
        Our models are implemented using the official code base for SuperPoint Transformer: \url{https://github.com/drprojects/superpoint_transformer}.

        \paragraph{Geometric features} Considering that PICS does not contain any color information, we train all our models on geometric information only.
        SuperPointTransformer takes several geometric features as an input, in addition to 3D coordinates, such as linearity, verticality, and elevation.
        Elevation is determined by using RANSAC~\cite{schnabel_ransac_2007} to find the ground plane.
        We observed that heuristic occasionally failed on PICS, producing outlier planes. Therefore, we pre-filtered the synthetic point clouds relative to the ground by analysing the Z-axis distribution~\cite{helene_macher_isprs-annals-II-5-W3-191-2015} and then applied RANSAC on the resulting point cloud.
        Pre-processing on the other datasets is unchanged.

        \paragraph{SPT hyperparameters} We select the hyperparameters based on the S3DIS variant described in the original paper, \ie 3 encoder blocks, 1 decoder block, shared dimension $D_\text{val}=64$, a small key space $D_\text{key}=4$ and 16 attention heads.

        \paragraph{Batch construction} For PICS, we follow the S3DIS data loading process, and merge the 7448 scans to there original 387 scenes. The batches for S3DIS are sampled from large tiles and from individual scans for ScanNet, INLUT3D and 3DSES. For PICS and S3DIS, each batch is composed of 4 random portions with a radius of 6m, while for the other datasets we use a batch size of 4 and pass entire scans. 
        For the validation step, we fit the original scene. However for PICS at $2\text{cm}$ resolution, scenes exceed V100-32G GPU memory capacity during validation; we therefore apply the same cropping strategy as during training. To address PICS's abundance of small objects, we opted to oversample classes relative to small object and sample the more represented classes (such as structural element). We set the $\text{sample\_segment\_by\_class}$ to True, to ensure proper class frequency representation during the batch creation. This parameter is used uniformly across all pretraining and finetuning experiments.

        \paragraph{Voxel size} To account for the difference in object sizes in the target datasets, we adapt the voxel size used to partition the superpoints in SPT.
        We use \SI{2}{\centi\meter} voxels for INLUT3D and 3DSES, which contain smaller objects compared to S3DIS. For the latter, we keep the original SPT voxel size of \SI{3}{\centi\meter}.
        For our two pretraining datasets (PICS and ScanNet), we train two models using these distinct voxel sizes.

        The ScanNet pretrained model achieves $61.4$ mIoU (\SI{2}{\centi\meter}) and $60.1$ mIoU (\SI{3}{\centi\meter}) on the ScanNet validation set. For PICS, SPT reach $73.2$ mIoU (\SI{2}{\centi\meter}) and $68.0$ (\SI{3}{\centi\meter}) on the validation scenes. For fine-tuning on downstream datasets, we select the pretrained model according to the voxel size of the target dataset (e.g., \SI{2}{\centi\meter} for INLUT3D and 3DSES, and \SI{3}{\centi\meter} for S3DIS). ScanNet is the only exception: although fine-tuning the \SI{3}{\centi\meter} SPT-SN model yields 68.4 mIoU under the extended training budget, this remains inferior to the performance of the \SI{2}{\centi\meter} model. Therefore, our SPT-SN model is based on \SI{2}{\centi\meter} voxelization, whereas our SPT-PICS model uses \SI{3}{\centi\meter} voxelization.
        
        \paragraph{Compute times} Partitioning on PICS takes $\approx$2 hours for the \SI{2}{\centi\meter} configuration and 3 hours for the \SI{3}{\centi\meter} configuration, while training required 37 hours (\SI{2}{\centi\meter}) and 18 hours (\SI{3}{\centi\meter}).
        For ScanNet, partitioning takes $\approx$ 2 hours in both \SI{2}{\centi\meter} and \SI{3}{\centi\meter} configurations, with training lasting 5h30 (\SI{3}{\centi\meter}) and 9h30 (\SI{2}{\centi\meter}).

\section{PICS composition and structure}\label{sec_appendix_PICS_diversity}

        \subsection{3D scene and object distribution}\label{appendix_3d_scene_diversity}

\begin{figure*}[t]
    \centering
    \begin{tikzpicture}
        \begin{axis}[
            ybar,
            ymode=log,
            log origin=infty,
            bar width=3pt,
            height=5cm, %
            width=17.5cm,
            tickwidth= 0pt,
            ylabel style={yshift=-5pt},
            enlarge x limits=0.01,
            ymajorgrids,
            grid style={draw=gray!50},
            xtick={0,1,2,3,4,5,6,7,8,9,10,11,12,13,14,15,16,17,18,19,20,21,22,23,24,25,26,27,28,29,30,31,32,33,34,35,36,37,38,39,40,41,42,43,44,45,46,47,48,49,50,51,52,53,54,55,56,57,58,59,60,61,62,63,64,65},
            ytick={10e1,10e2,10e3,10e4,10e5},
            xticklabels={Nature Trinkets,Bottle,Book Stack,Jar,Bowl,Food Bag,Book Column,Food Box,Can,Bookcase,Cabinet,Hardware,Cup,Ceiling Light,Planter,Wineglass,Large Shelf,Large Planter,Pillow,Wall Art,Desk Lamp,Cell Shelf,Chair,Mirror,Fork,Knife,Spoon,Kitchen Cabinet,Rug,Blanket,Floor Lamp,Desk,Mattress,Towel,Bed,Toilet,Standing Sink,Pot,Plate,Monitor,Chopsticks,Sofa,TV Stand,Pan,Table Dining,Oven,Fruit,Box Comforter,Kitchen Space,Comforter,Side Table,Bathtub,TV,Dishwasher,Fridge,Tap,Sink,Fruit Container,Vase,Microwave,Balloon,Office Chair,Sidetable Desk,Coffee Table,Kitchen Island,Bar Chair},
            ylabel={\footnotesize Number of objects},
            xticklabel style={rotate=60, anchor=east, font=\tiny, align=right},
            ymax=100000,
            legend style={at={(0.76,0.98)}, anchor=north, legend columns=-1},
            ]
            
            \addplot [fill=goldenyellow] coordinates{
                (0,92427)(1,43785)(2,18408)(3,8304)(4,6747)(5,6556)(6,5877)(7,5778)(8,4249)(9,3839)
                (10,3659)(11,3436)(12,3122)(13,2965)(14,2948)(15,2844)(16,2559)(17,2558)(18,2248)(19,2234)
                (20,2228)(21,1772)(22,1750)(23,1449)(24,1349)(25,1306)(26,1270)(27,1268)(28,1192)(29,1176)
                (30,1166)(31,916)(32,904)(33,904)(34,904)(35,832)(36,831)(37,800)(38,796)(39,708)
                (40,587)(41,481)(42,435)(43,402)(44,389)(45,376)(46,355)(47,352)(48,295)(49,280)
                (50,254)(51,195)(52,187)(53,156)(54,155)(55,154)(56,154)(57,132)(58,126)(59,78)
                (60,56)(61,50)(62,48)(63,47)(64,13)(65,3)
            };
        \end{axis}
    \end{tikzpicture}
    \caption[Distribution of PICS objects.]{Distribution of PICS objects based on number of instances. This shows the diversity of objects included in PICS thanks to the procedural generation.}
    \label{fig:histogram_PICS_objects}
\end{figure*}
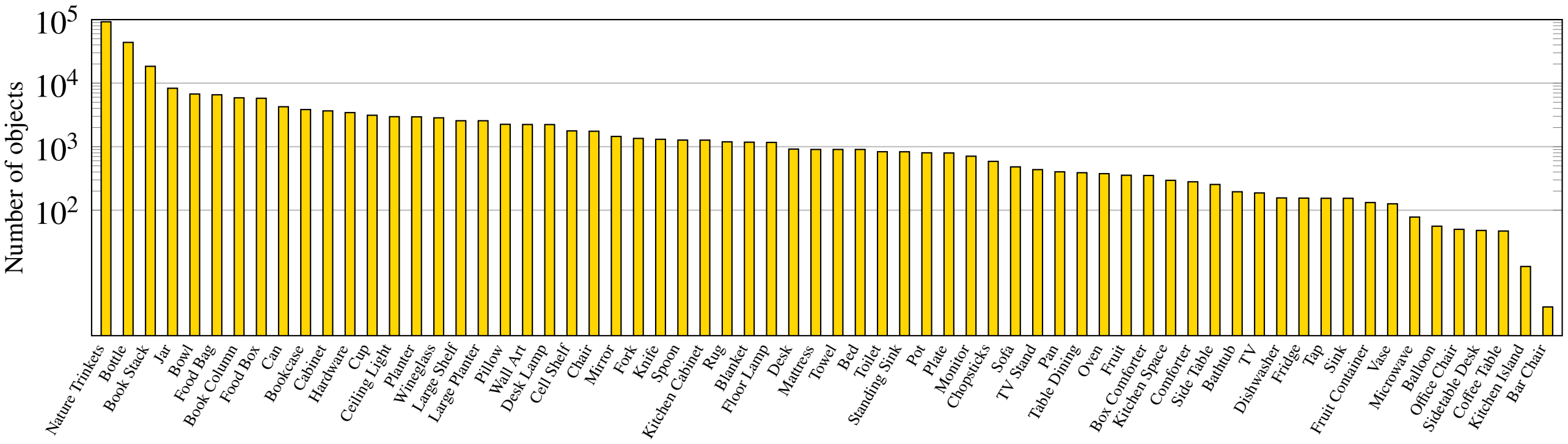

        \insecref{fig:histogram_PICS_objects} illustrates the distribution of object instances in PICS, categorized by classes (excluding structural elements, \ie floors, walls and ceilings).
        It demonstrates the diversity of objects present in our synthetic dataset.
        As expected for real-world indoor scenes, the distribution follows a long-tailed pattern; small decorative and everyday objects such as ``Nature Trinkets'', ``Bottle'' and ``Book Stack'' appear extremely frequently (up to $10^5$ instances), while larger furniture or functional objects such as ``Kitchen Island'', ``Office Chair'' and ``Bar Chair'' are comparatively rare.
        This imbalance mirrors the class distribution observed in real world datasets.
        It is worth noting that, while these objects are a lot more numerous, they are also smaller and therefore end up representing \emph{less} samples in the point clouds.

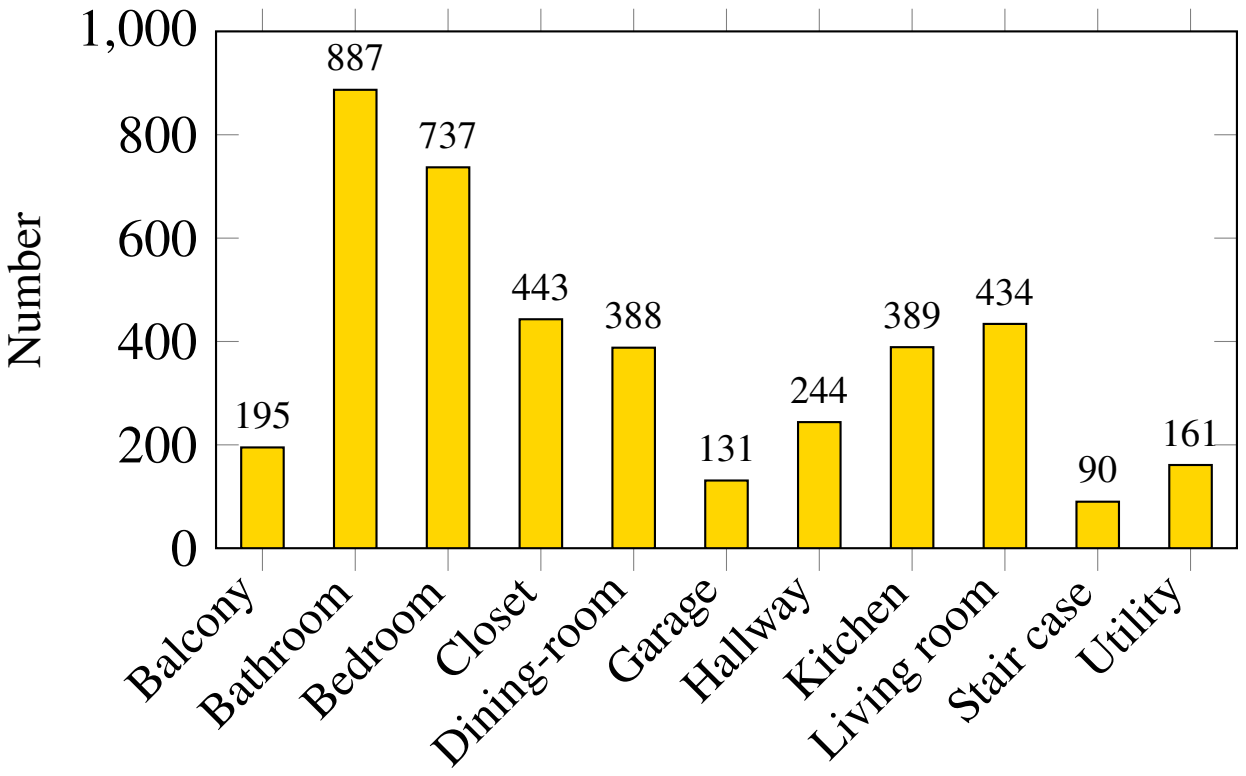
\begin{figure}[t]
    \centering
    \begin{tikzpicture}
        \begin{axis}[
            ybar,
            bar width=8pt,
            height=5cm, %
            width=\linewidth,
            enlarge x limits=0.05,
            ylabel={\small Number},
            xticklabel style={rotate=45, anchor=east, font=\small, align=right},
            xtick={0,1,2,3,4,5,6,7,8,9,10},
            xticklabels={Balcony, Bathroom, Bedroom, Closet, Dining-room, Garage, Hallway, Kitchen, Living room, Stair case, Utility},
            ymax=1000,
            ymin=0,
            nodes near coords,
            nodes near coords align={vertical},
            nodes near coords style={font=\scriptsize},
        ]
        \addplot [fill=goldenyellow, draw=black] coordinates {
            (0,195)
            (1,887)
            (2,737)
            (3,443)
            (4,388)
            (5,131)
            (6,244)
            (7,389)
            (8,434)
            (9,90)
            (10,161)
        };
        \end{axis}
    \end{tikzpicture}
    \caption[Distribution of room types categories across PICS.]{Distribution of room types across PICS' scenes. For a list of available room types in Infinigen Indoors, refer to Raistrick et al.~\cite{infinigen2024indoors}.}
    \label{tab:PICS_stats}
\end{figure}

\begin{figure}[t]
            \begin{subfigure}[b]{\linewidth}
                \includegraphics[width=\linewidth]{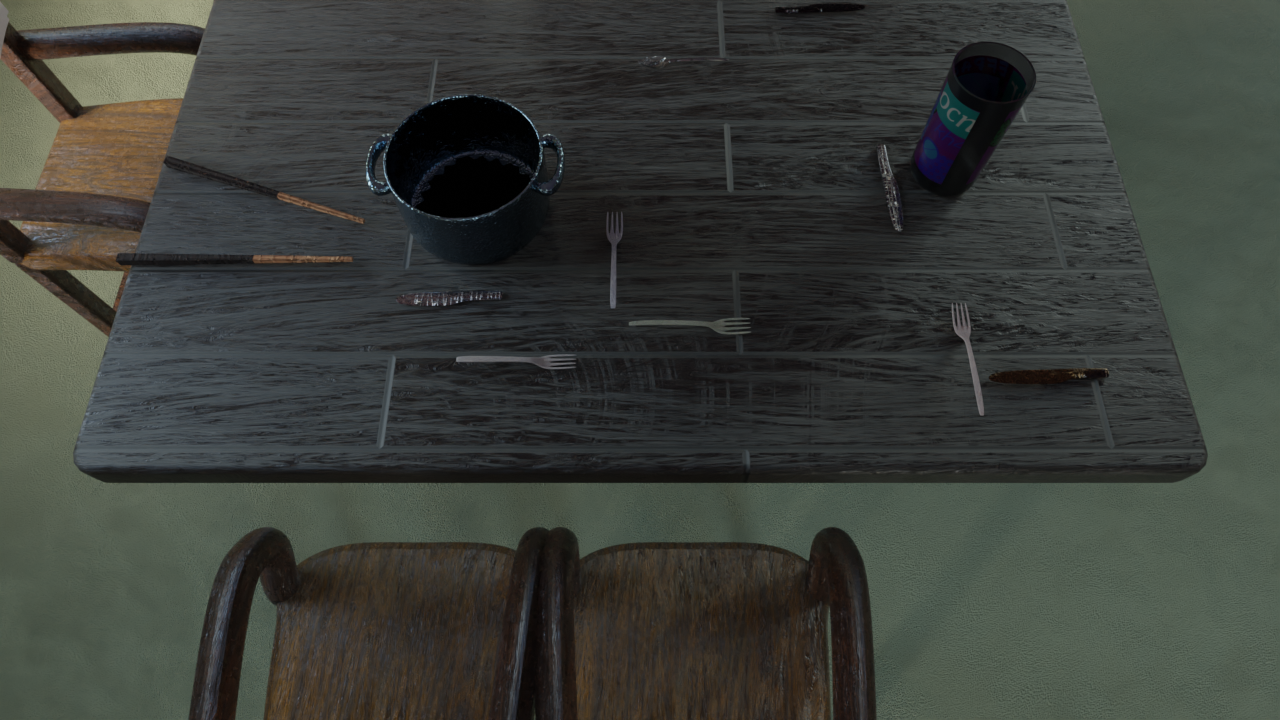}
           \caption{Various cutlery and glasses set on a dining table}
                \label{fig:fork_and_spoon}
            \end{subfigure}
            \begin{subfigure}[b]{\linewidth}
                \includegraphics[width=\linewidth]{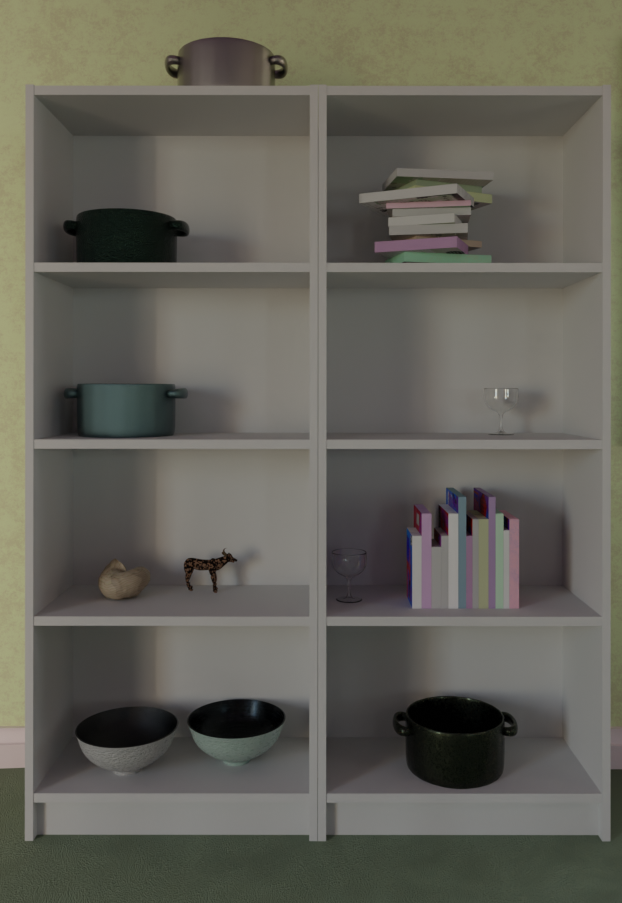}
           \caption{Shelf containing several small trinkets and books}
                \label{fig:shelf_containing_objects}
            \end{subfigure}
            \caption[Examples of small objects present in PICS.]{Scenes rendered by Infinigen Indoors contain a variety of small objects.%
            }
            \label{fig:PICS_small_objects}
    \end{figure}

        To illustrate the diversity of our indoor environments further, \cref{tab:PICS_stats} reports the number of rooms classified by type in PICS. We leverage the room taxonomy of Infinigen Indoors~\cite{infinigen2024indoors}, where some rooms are over-represented, as is often the case in real-world environments (such as ``Bathroom'' and ``Bedroom''). 
        As illustrated in \insecref{fig:PICS_small_objects}, reliance on Infinigen Indoor enables us to generate highly detailed scenes with many objects rarely labeled -- and generally considered as ``clutter'' -- in real datasets, such as ``fork'', ``spoon'' and ``book''.
        
    \subsection{Door opening and pathway} 
\begin{figure}
            \centering
            \includegraphics[width=\linewidth]{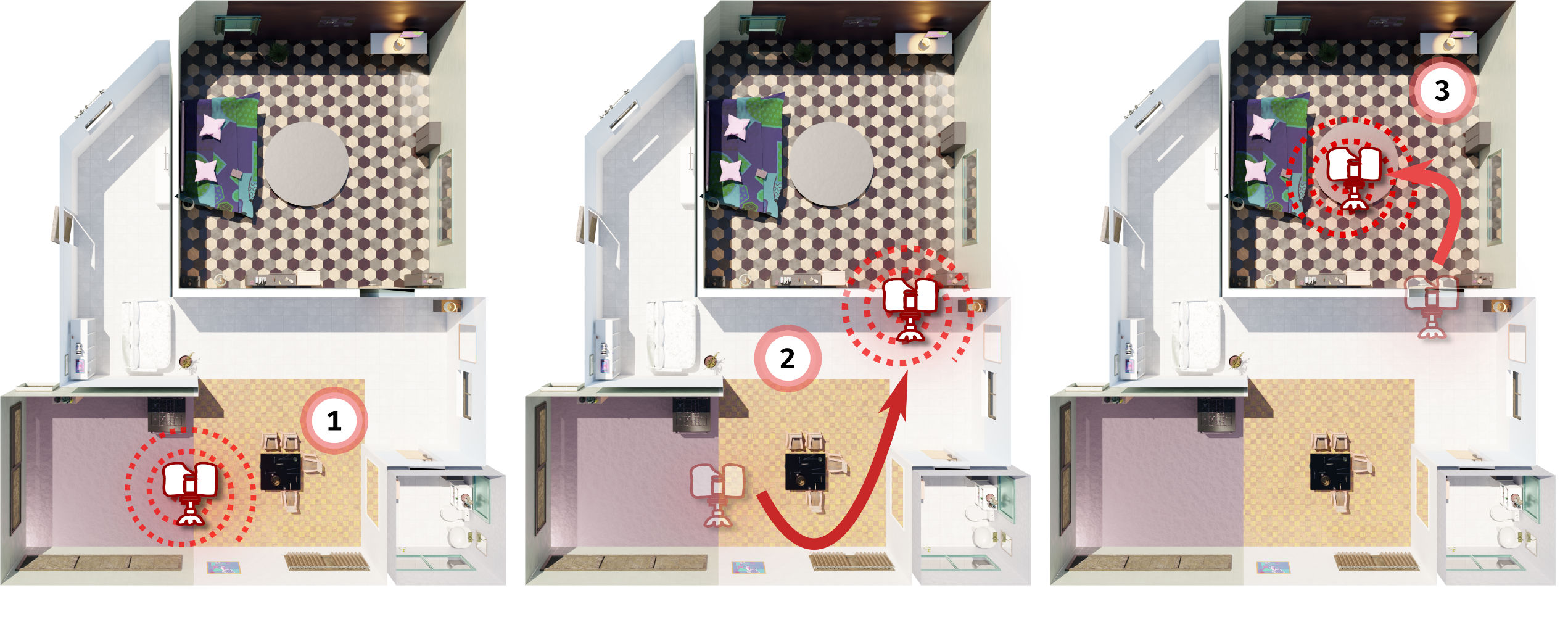}
            \caption{Illustration of our TLS acquisition process, which mimics how human surveyors scan buildings. (1) We perform a TLS scan of one room. (2) We open the door to the next room and perform a scan at the threshold. (3) We complete the TLS acquisition within the new room.}
            \label{virtual_acquisition_process}
        \end{figure}

A scene contains multiple rooms, so the virtual survey must model the sensor path by specifying i) the virtual sensor locations and ii) the door positions. In real-world acquisition, multiple scans reconstruct the environment, with scans below doors used for linking and registering the point clouds.
        We mimic an operator's movement in an indoor survey, as in \insecref{virtual_acquisition_process}. The sensor is placed at the room center to perform a scan. Next, the connecting door is fully opened to perform a ``linking'' scan at its threshold. Then, this door is left open at a random angle, and the virtual TLS is moved to the center of the next room. This process is repeated for all rooms.%

    \subsection{Dataset structure}

    \paragraph{Semantic segmentation} The object diversity presented in\insecref{appendix_3d_scene_diversity} directly translates into the semantic segmentation taxonomy of IPCS. We build this taxonomy from the native Blender object names, for an easier mapping between the original 3D scenes and the point clouds.
    This also ensures that we preserve a fine-grained and semantically consistent labeling scheme across all generated scenes.
    We consider 80 classes, detailed in \cref{tab:semantic-classes}, that are hierarchically organized into eight high-level categories (\ie structural elements, furniture, tableware, appliances, decorations, etc.) to facilitate readability and downstream analysis.
        
    \begin{table}[t]
        \centering
        \caption{PICS semantic class list (80 classes), grouped by category and sorted by ID.}
        \label{tab:semantic-classes}
        \footnotesize
        \renewcommand{\arraystretch}{1.05}
        \setlength{\tabcolsep}{2pt}
        \begin{tabular}{@{}llllllll@{}}
        \toprule
        \textbf{ID} & \textbf{Class} & \textbf{ID} & \textbf{Class} & \textbf{ID} & \textbf{Class} & \textbf{ID} & \textbf{Class} \\
        \midrule
        \multicolumn{8}{l}{\textit{Structural Elements}} \\
        \midrule
        12 & cantilever stairs & 13 & ceiling & 24 & floor & 31 & glass door \\
        40 & lite door & 41 & louver door & 51 & panel door & 61 & coving \\
        62 & base board & 64 & spiral stairs & 67 & straight stairs & 75 & wall \\
        77 & window & & & & & & \\
        \midrule
        \multicolumn{8}{l}{\textit{Furniture}} \\
        \midrule
        1 & bar chair & 2 & bathtub & 3 & bed & 5 & blanket \\
        10 & box comforter & 15 & cell shelf & 16 & chair & 18 & coffee table \\
        19 & comforter & 21 & desk & 34 & kitchen cabinet & 39 & large shelf \\
        42 & mattress & 48 & office chair & 52 & pillow & 57 & sidetable \\
        58 & bookcase & 59 & cabinet & 60 & sink & 63 & sofa \\
        66 & standing sink & 68 & table dining & 70 & toilet & & \\
        \midrule
        \multicolumn{8}{l}{\textit{Appliances}} \\
        \midrule
        4 & fridge & 23 & dishwasher & 44 & microwave & 46 & monitor \\
        49 & oven & 72 & tv & 73 & tv stand & & \\
        \midrule
        \multicolumn{8}{l}{\textit{Decorations}} \\
        \midrule
        0 & balloon & 38 & large planter & 45 & mirror & 47 & nature trinkets \\
        53 & planter & 56 & rug & 74 & vase & 76 & wall art \\
        \midrule
        \multicolumn{8}{l}{\textit{Lighting}} \\
        \midrule
        14 & ceiling light & 22 & desk lamp & 25 & floor lamp & & \\
        \midrule
        \multicolumn{8}{l}{\textit{Tableware \& Small Objects}} \\
        \midrule
        8 & bottle & 9 & bowl & 11 & can & 17 & chopsticks \\
        20 & cup & 26 & food bag & 27 & foodbox & 28 & fork \\
        29 & fruit & 30 & fruit container & 33 & jar & 37 & knife \\
        54 & plate & 65 & spoon & 69 & tap & 78 & wineglass \\
        \midrule
        \multicolumn{8}{l}{\textit{Kitchen \& Cooking}} \\
        \midrule
        35 & kitchen island & 36 & kitchen space & 50 & pan & 55 & pot \\
        \midrule
        \multicolumn{8}{l}{\textit{Miscellaneous}} \\
        \midrule
        6 & book column & 7 & bookstack & 32 & hardware & 43 & meshed \\
        71 & towel & 79 & scan artifacts & & & & \\
        \bottomrule
        \end{tabular}
    \end{table}

    \paragraph{PICS structure}
    We release PICS at \url{https://merizetm.github.io/PICS/}, both the annotated point clouds and the raw 3D scenes. Moreover, a tiny preview version of PICS is accessible through this HuggingFace link: \url{https://huggingface.co/datasets/merizetm/TinyPICS}.
    
    The structure of PICS is detailed in\insecref{fig:appendix_ipcs_tree_structure}.
    Each virtual TLS scan is stored as a Parquet file and grouped by scene, with each scene identified by a unique alphanumeric ID.
    Every Parquet file contains XYZ coordinates, LiDAR intensity and an instance label for each point. Alongside the Parquet files, each scene directory includes a scene-specific  JSON file mapping instance IDs to their corresponding Infinigen Indoors objects names (\eg \texttt{\small BottleFactory(3947812).spawn\_asset(978486)}, \texttt{\small NatureShelfTrinketsFactory(2128359)\-.spawn\-\_asset(7969023)}).
    Finally, we provide a global JSON  file (\texttt{name2classes.json}) maps these object names to our 80 semantic segmentation classes (see\insecref{tab:semantic-classes}), enabling the creation of semantic labels through a simple two-step lookup: instance ID $\rightarrow$ object name $\rightarrow$ semantic class.
    \begin{figure}
        \centering
        \begin{verbatim}
        IPCS/
        |-- scene_0001/
        | # XYZ + Intensity + Instance_ID
        |   |-- scan_01.parquet
        |   |-- scan_02.parquet
        |   |-- ...
        |   `-- scene_0001_labels.json
        |-- scene_0002/
        |   `-- ...
        |-- scene_000i/
        |   `-- ...
        | # Mapping: Object Name 
        | #         -> Semantic Class
        |-- name2classes.json   
        |-- README.md
        \end{verbatim}
        \caption{Directory structure of the PICS dataset.}
        \label{fig:appendix_ipcs_tree_structure}
    \end{figure}

\begin{figure*}
        \centering
            \begin{subfigure}[b]{0.31\textwidth}
                \includegraphics[width=\linewidth]{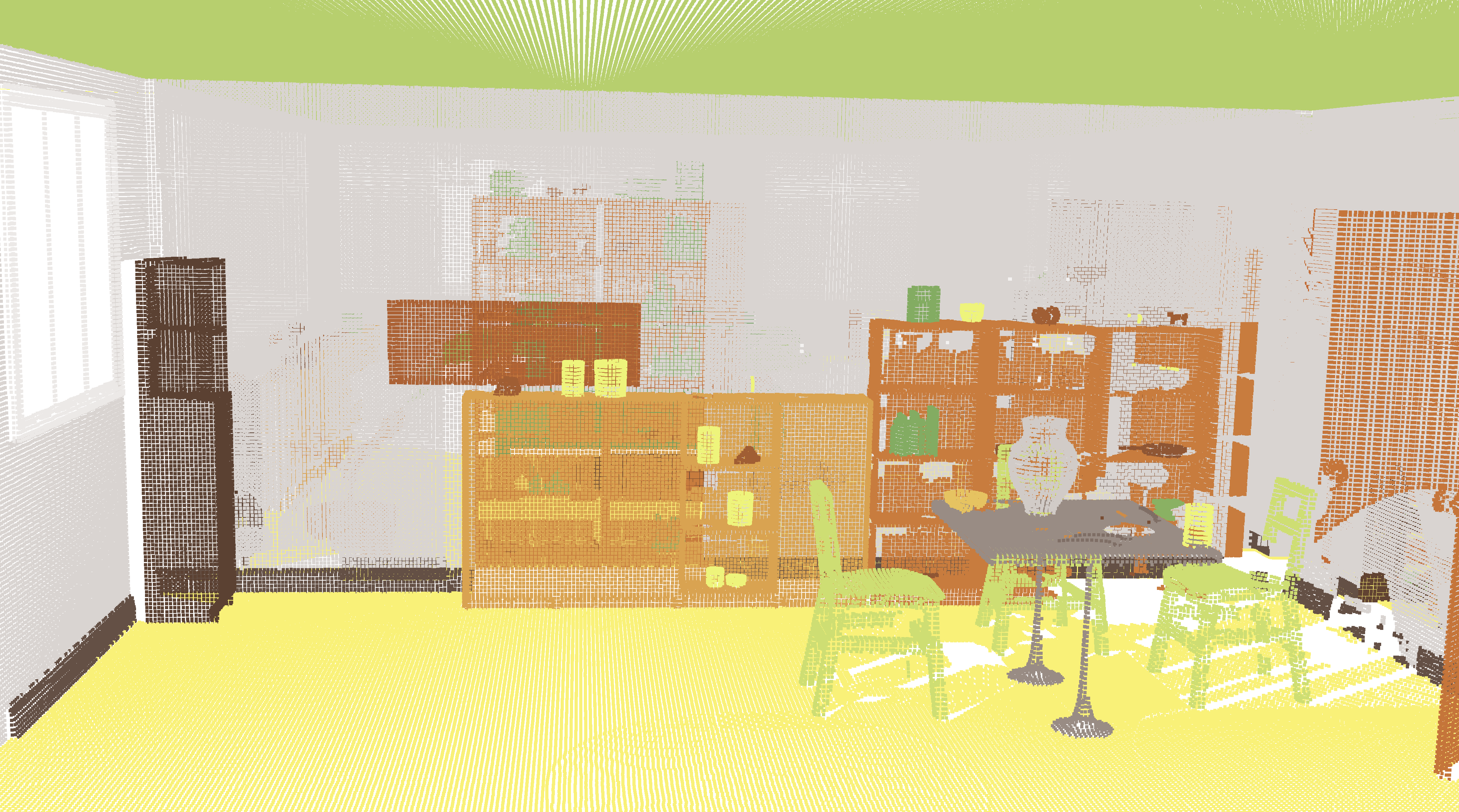}
           \caption{SPT prediction - ``223bc27d''}
                \label{fig:ipcs_223bc27d_prediction}
            \end{subfigure}
            \begin{subfigure}[b]{0.31\textwidth}
                \includegraphics[width=\linewidth]{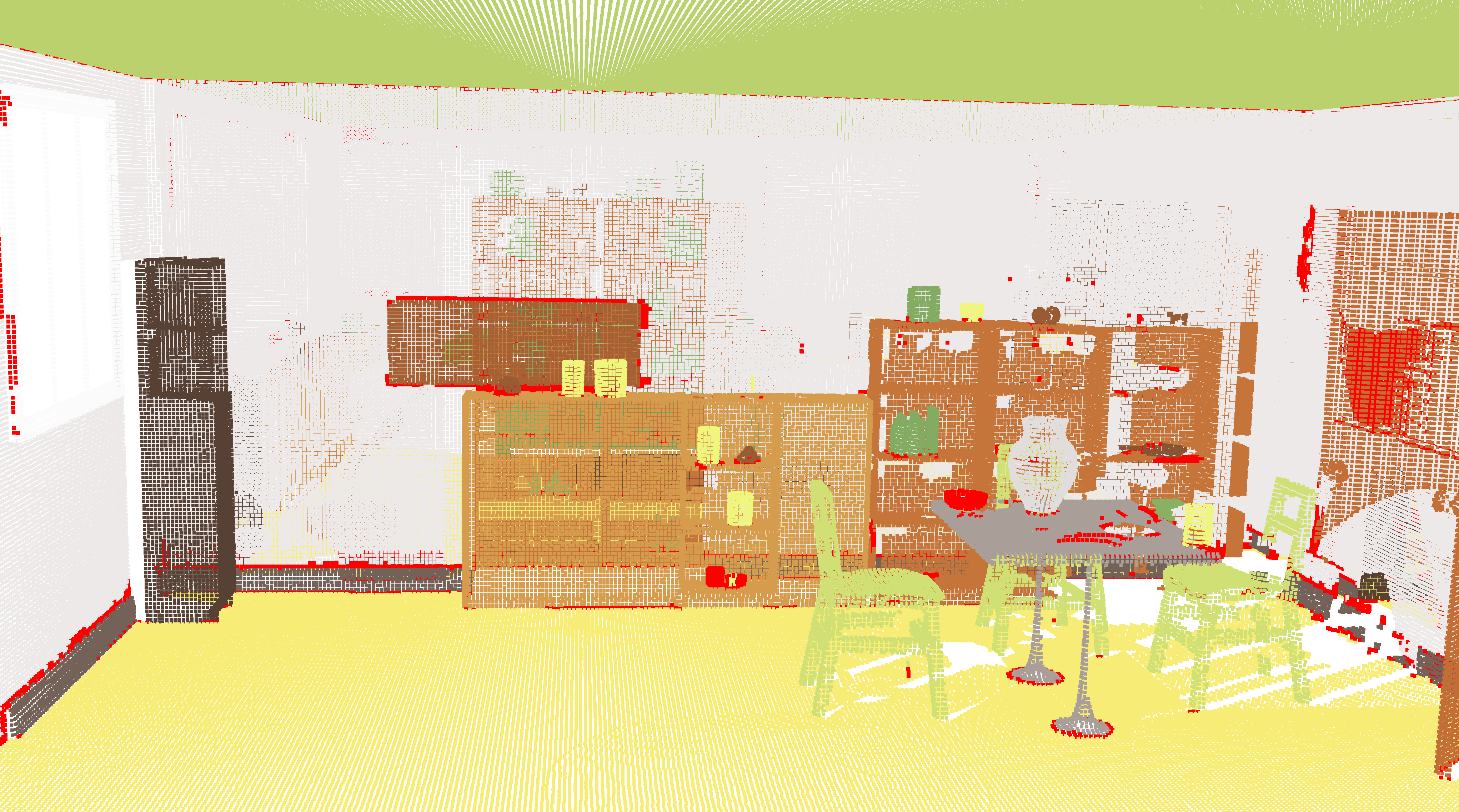}
           \caption{Errors shown in red - ``223bc27d''}
           
                \label{fig:ipcs_223bc27d_prediction_error}
            \end{subfigure}
            \begin{subfigure}[b]{0.31\textwidth}
                \includegraphics[width=\linewidth]{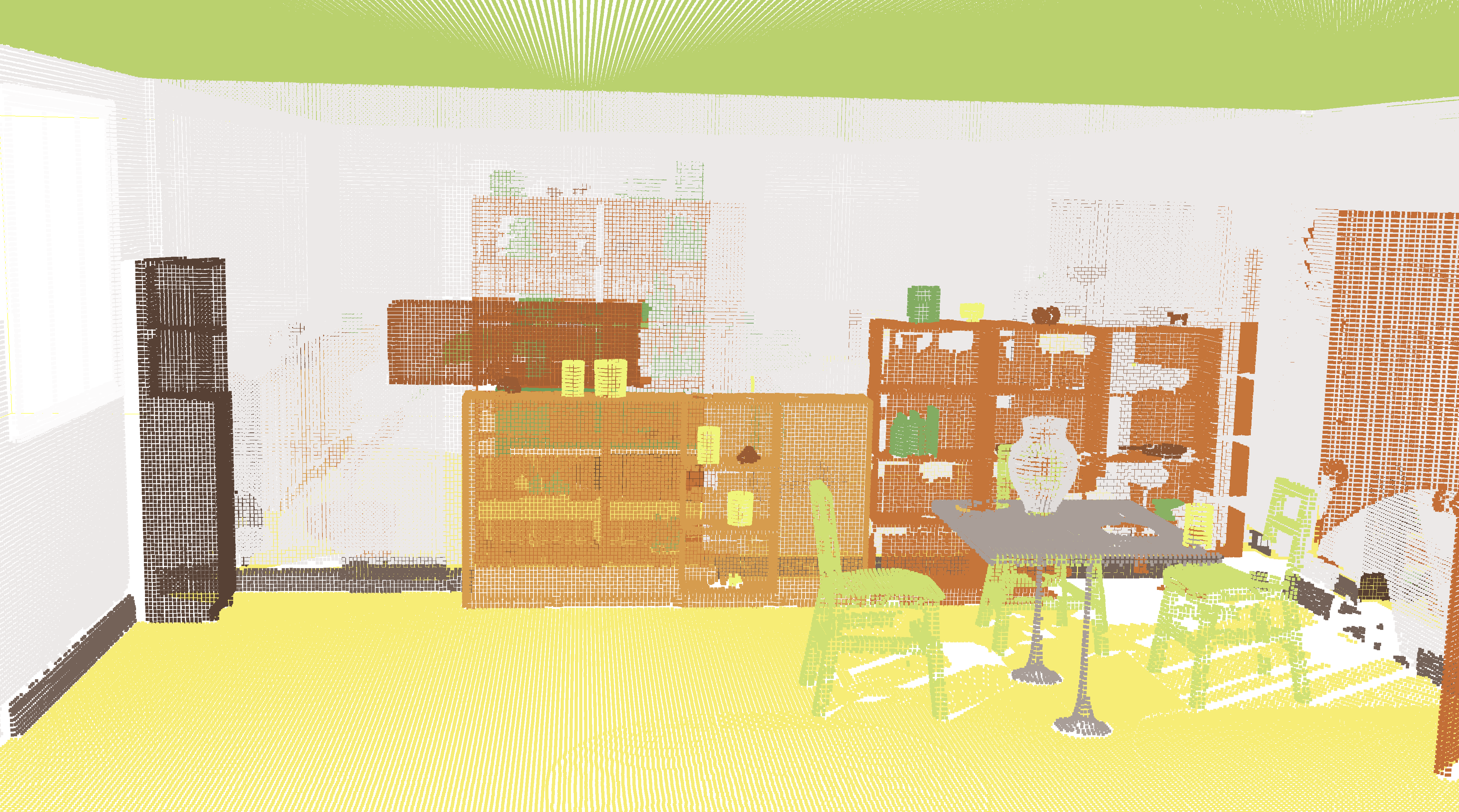}
                \caption{Ground truth - ``223bc27d''}
           
            \label{fig:ipcs_223bc27d_ground_truth}
            \end{subfigure}

            \begin{subfigure}[b]{0.31\textwidth}
                \includegraphics[width=\linewidth]{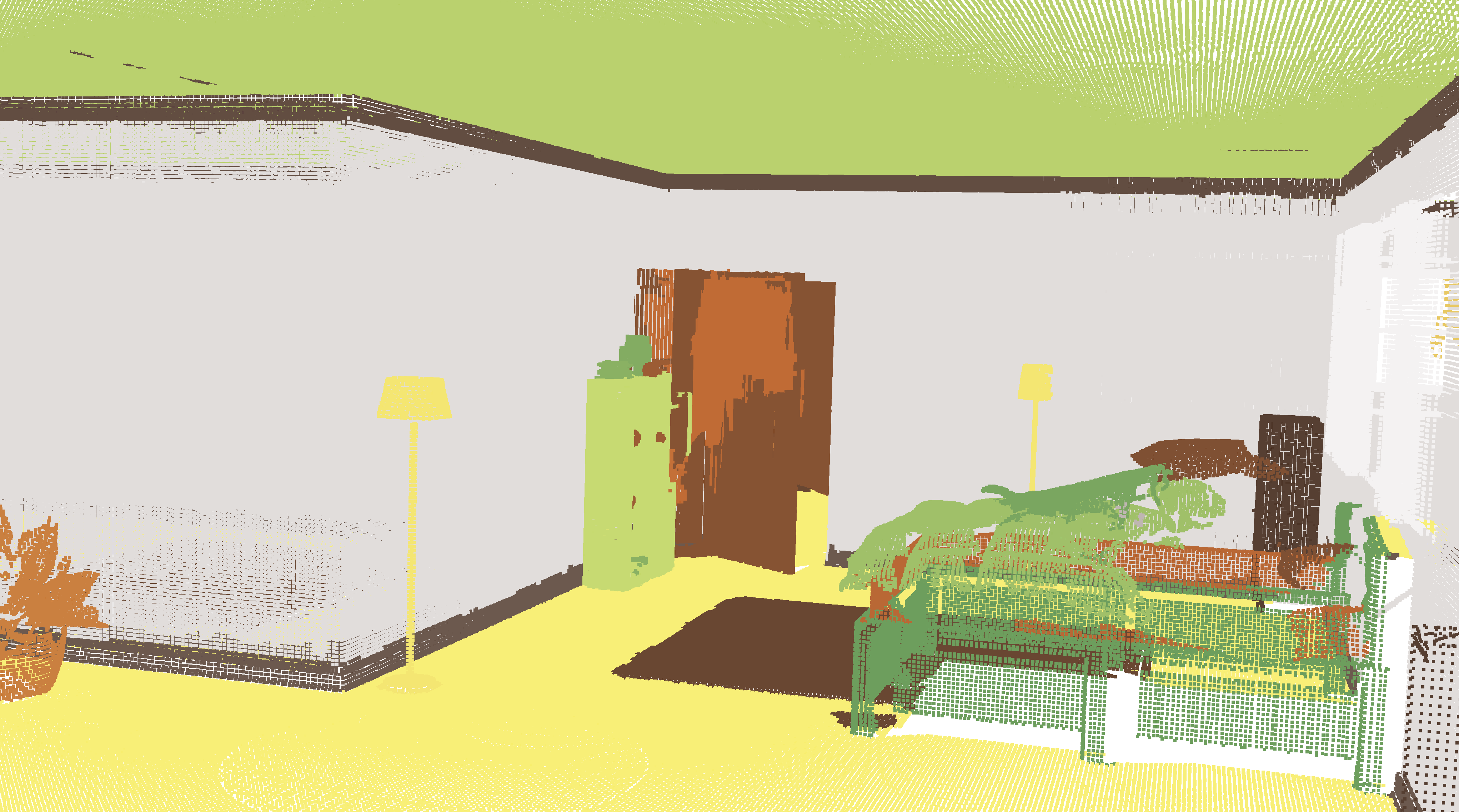}
           \caption{SPT prediction - ``2bd91acc''}
                \label{fig:ipcs_2bd91acc_prediction}
            \end{subfigure}
            \begin{subfigure}[b]{0.31\textwidth}
                \includegraphics[width=\linewidth]{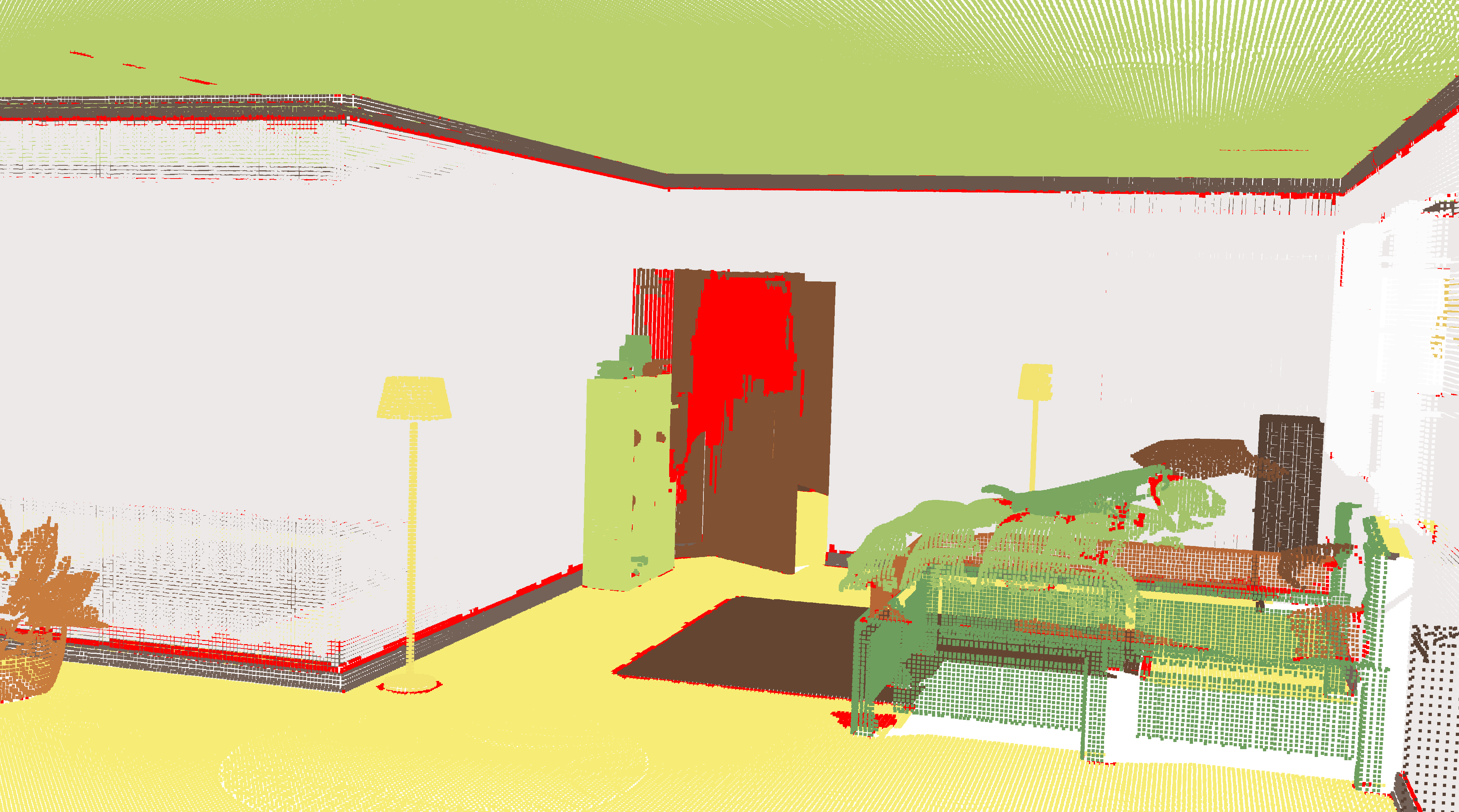}
           \caption{Errors shown in red - ``2bd91acc''}
           
                \label{fig:ipcs_2bd91acc_prediction_error}
            \end{subfigure}
            \begin{subfigure}[b]{0.31\textwidth}
                \includegraphics[width=\linewidth]{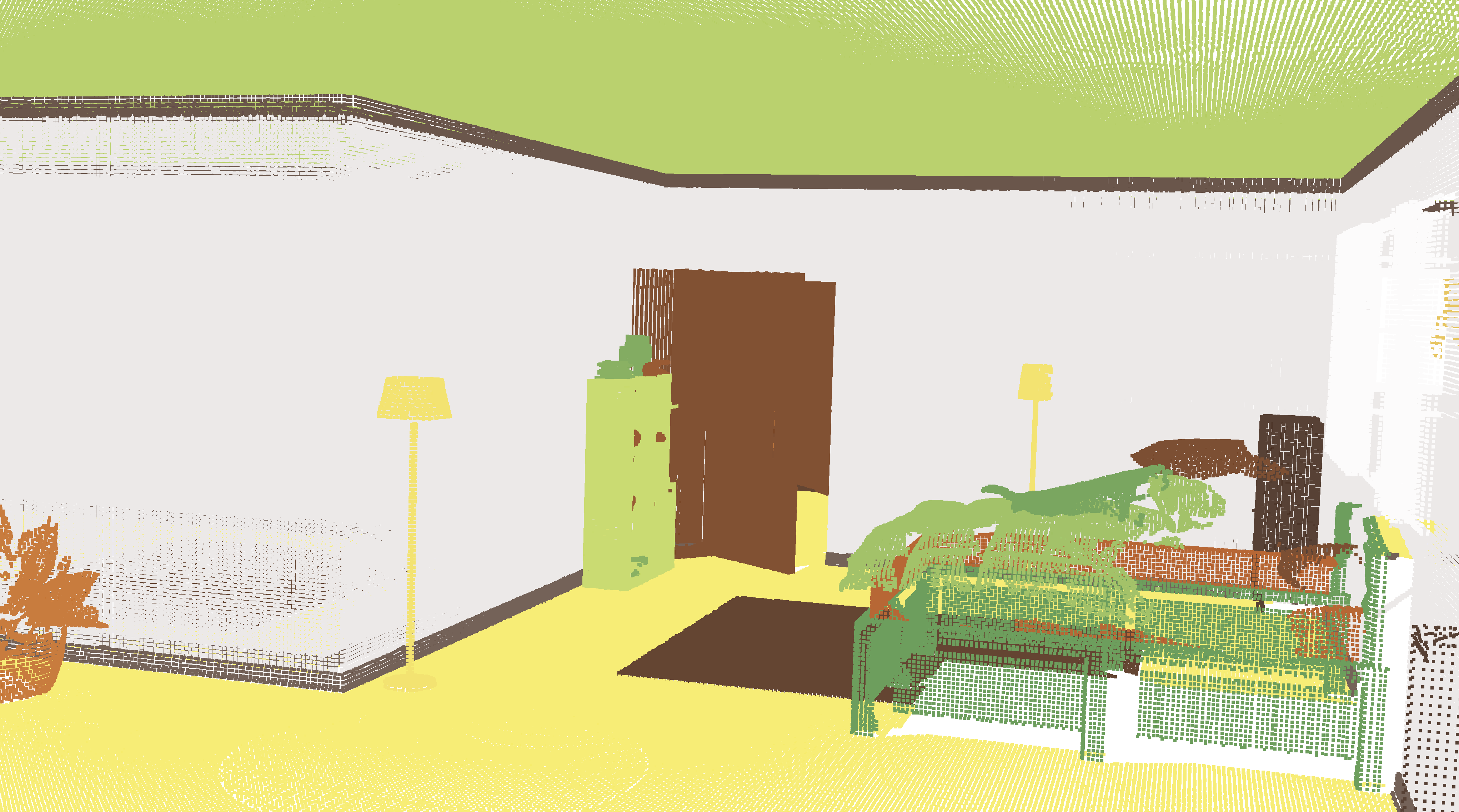}
                \caption{Ground truth - ``2bd91acc''}
           
            \label{fig:ipcs_2bd91acc_ground_truth}
            \end{subfigure}

            \begin{subfigure}[b]{0.31\textwidth}
                \includegraphics[width=\linewidth]{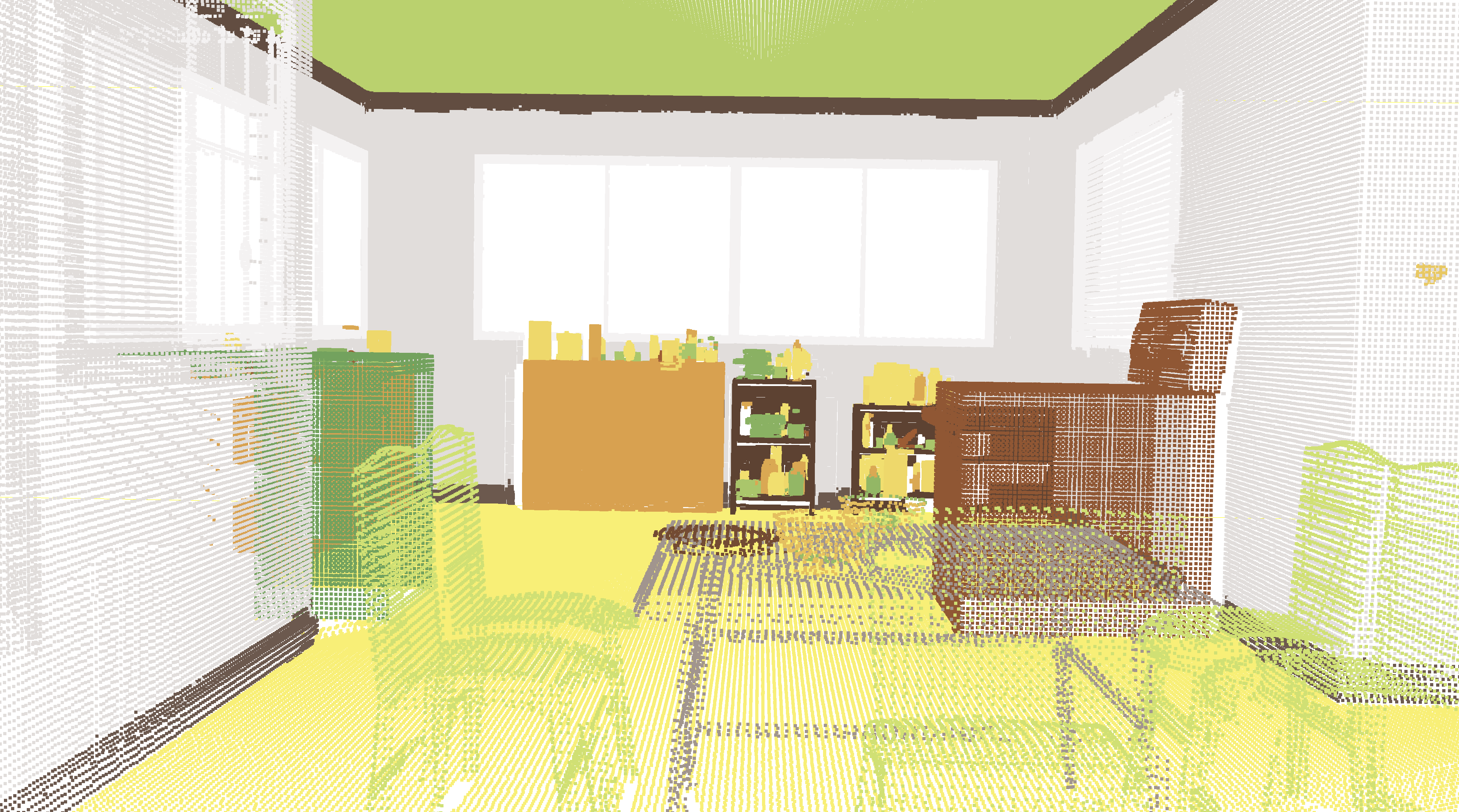}
           \caption{SPT prediction - ``2bd91ac''}
                \label{fig:ipcs_2bd91acc_prediction_kitchen}
            \end{subfigure}
            \begin{subfigure}[b]{0.31\textwidth}
                \includegraphics[width=\linewidth]{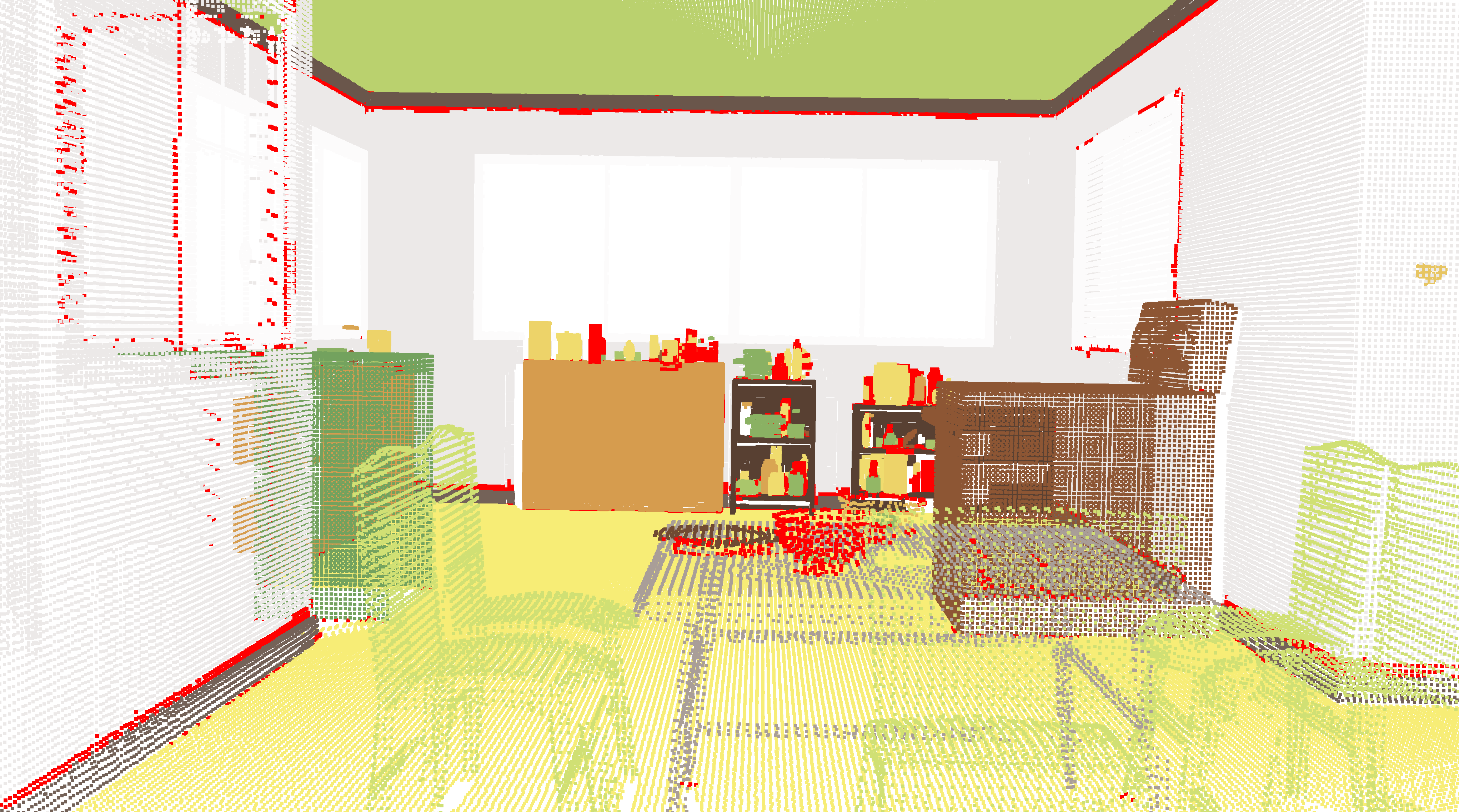}
           \caption{Errors shown in red - ``2bd91acc''}
           
                \label{fig:ipcs_2bd91acc_prediction_kitchen_error}
            \end{subfigure}
            \begin{subfigure}[b]{0.31\textwidth}
                \includegraphics[width=\linewidth]{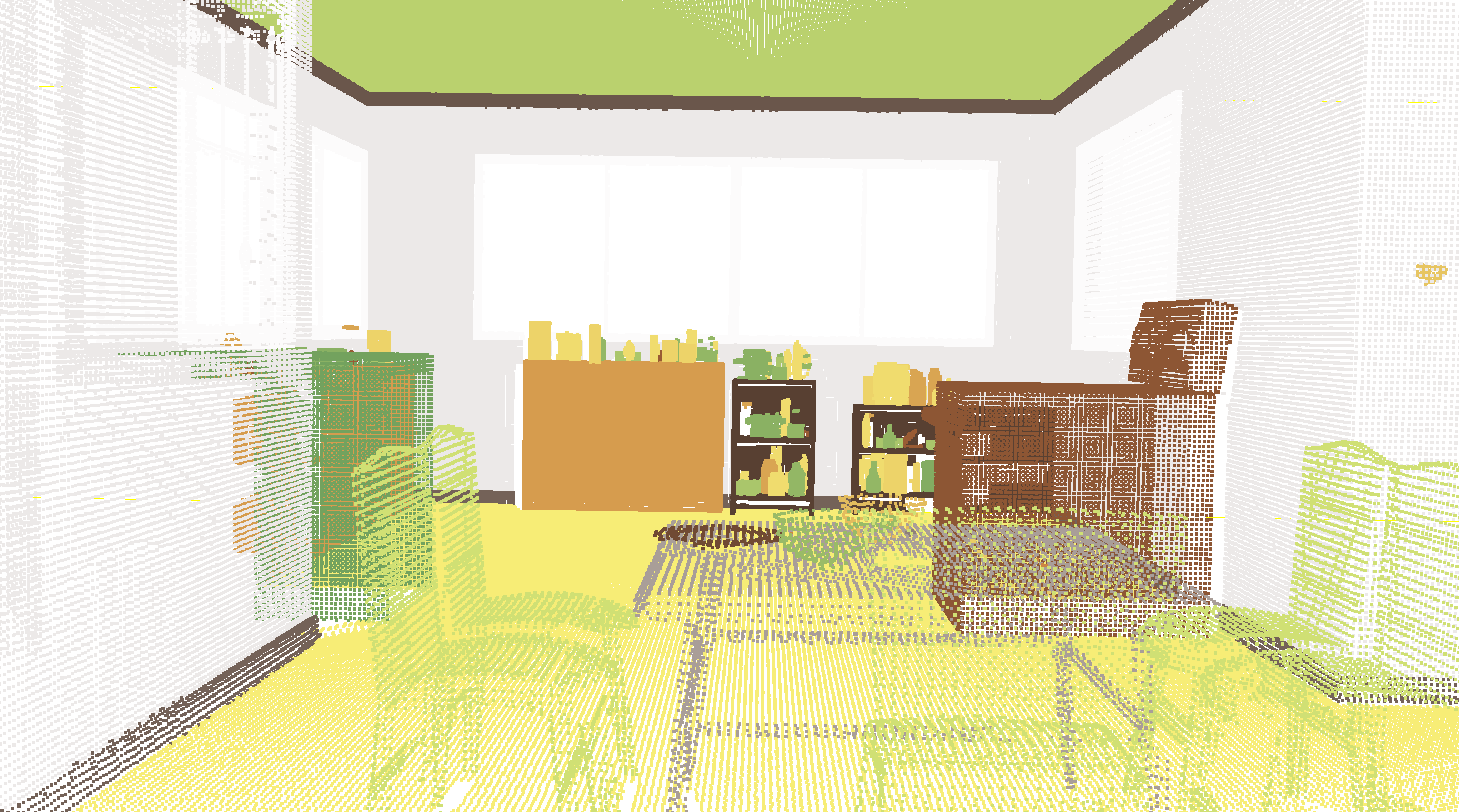}
                \caption{Ground truth - ``2bd91acc''}
           
            \label{fig:ipcs_2bd91acc_ground_truth_kitchen}
            \end{subfigure}
            
            \caption{Segmentation predictions and ground truth for two scenes from PICS (``223bc27d'' and ``2bd91acc''). In \cref{fig:ipcs_2bd91acc_prediction_error}, \cref{fig:ipcs_2bd91acc_prediction_error} and \cref{fig:ipcs_2bd91acc_prediction_kitchen_error}, incorrectly predicted points are highlighted in red. Since ``Scan artifacts'' are not learned during the pretraining, they are deleted from illustration.  Semantic classes are assigned distinct colors sampled from a continuous color ramp (light green $\rightarrow$ yellow $\rightarrow$ orange $\rightarrow$ brown $\rightarrow$ dark gray $\rightarrow$ white) and are ordered alphabetically.
            }
            \label{fig:spt_pics_visu}
    \end{figure*}

    \paragraph{PICS pretraining}
        \cref{tab:pics-iou} presents the best validation IoU obtained by SPT on IPCS, with a voxel size of \SI{2}{\centi\meter}. SPT correctly segments structural elements such as ``Ceiling'' ($99.4$\% IoU), ``Floor'' ($98.3$\% IoU), and ``Wall'' ($96.5$\% IoU). Moreover, SPT performs well on much smaller objects such as ``Chair'' ($99.0$\% IoU) and ``Balloon'' ($88.9$\% IoU). 
        Qualitative examples from \cref{fig:spt_pics_visu} are consistent with these quantitative results, illustrating accurate segmentation for a wide range of objects in PICS. Most misclassifications occur at object boundaries or on small objects. These results, along with the overall mIoU of 73.2\%, suggest that SPT successfullt learns to distinguish PICS's diverse semantic classes, a necessary condition for effective pretraining representations.

        \begin{table*}
        \centering
        \caption{SPT per-class IoU (\%) on the PICS validation set. mIoU = 73.2\%.}
        \label{tab:pics-iou}
        \renewcommand{\arraystretch}{1.05}
        \setlength{\tabcolsep}{8pt}
        \begin{tabular}{@{}llr @{\hskip 0.7cm}llr @{\hskip 0.7cm}llr@{}}
        \toprule
        \textbf{ID} & \textbf{Class} & \textbf{IoU} & \textbf{ID} & \textbf{Class} & \textbf{IoU} & \textbf{ID} & \textbf{Class} & \textbf{IoU} \\
        \midrule
        0  & balloon           & 88.9 & 1  & \textit{bar chair}$^\dagger$ & --   & 2  & bathtub         & 98.4 \\
        3  & bed               & 95.7 & 4  & fridge          & 78.6 & 5  & blanket         & 69.6 \\
        6  & book column       & 74.0 & 7  & bookstack       & 86.2 & 8  & bottle          & 77.5 \\
        9  & bowl              & 76.7 & 10 & box comforter   & 89.2 & 11 & can             & 40.7 \\
        12 & cantilever stairs & 0.0  & 13 & ceiling         & 99.4 & 14 & ceiling light   & 83.6 \\
        15 & cell shelf        & 85.2 & 16 & chair           & 99.0 & 17 & chopsticks      & 11.7 \\
        18 & coffee table      & 97.5 & 19 & comforter       & 70.6 & 20 & cup             & 60.9 \\
        21 & desk              & 84.5 & 22 & desk lamp       & 91.8 & 23 & dishwasher      & 81.0 \\
        24 & floor             & 98.3 & 25 & floor lamp      & 88.1 & 26 & food bag        & 44.9 \\
        27 & foodbox           & 42.9 & 28 & fork            & 1.2  & 29 & fruit           & 80.0 \\
        30 & fruit container   & 42.4 & 31 & glass door      & 67.5 & 32 & hardware        & 57.3 \\
        33 & jar               & 58.5 & 34 & kitchen cabinet & 88.7 & 35 & kitchen island  & 87.2 \\
        36 & kitchen space     & 96.1 & 37 & knife           & 2.2  & 38 & large planter   & 98.7 \\
        39 & large shelf       & 89.7 & 40 & lite door       & 65.1 & 41 & louver door     & 72.7 \\
        42 & mattress          & 84.4 & 43 & meshed          & 60.6 & 44 & microwave       & 96.3 \\
        45 & mirror            & 25.0 & 46 & monitor         & 89.9 & 47 & nature trinkets & 70.5 \\
        48 & office chair      & 85.9 & 49 & oven            & 95.1 & 50 & pan             & 71.8 \\
        51 & panel door        & 77.0 & 52 & pillow          & 88.3 & 53 & planter         & 80.2 \\
        54 & plate             & 68.7 & 55 & pot             & 61.8 & 56 & rug             & 93.7 \\
        57 & sidetable         & 69.9 & 58 & bookcase        & 85.7 & 59 & cabinet         & 89.7 \\
        60 & sink              & 69.9 & 61 & coving          & 76.8 & 62 & base board      & 75.0 \\
        63 & sofa              & 99.1 & 64 & spiral stairs   & 89.5 & 65 & spoon           & 4.3  \\
        66 & standing sink     & 97.7 & 67 & straight stairs & 41.9 & 68 & table dining    & 95.9 \\
        69 & tap               & 51.7 & 70 & toilet          & 95.3 & 71 & towel           & 59.9 \\
        72 & tv                & 77.5 & 73 & tv stand        & 73.9 & 74 & vase            & 89.9 \\
        75 & wall              & 96.5 & 76 & wall art        & 39.5 & 77 & window          & 88.2 \\
        78 & wineglass         & 69.6 & 79 & \textit{scan artifacts}$^\dagger$ & -- & & & \\
        \bottomrule
        \end{tabular}
        
        {\footnotesize $^\dagger$ Classes not evaluated or absent from the validation set.}
        \end{table*}

\section{LitePT experiments}
    To validate the contribution of PICS dataset to point cloud segmentation task, we test a second deep architecture: LitePT~\cite{Lite_PT_Yue_2026_CVPR}. As for SPT, we prioritize LitePT due to its computational efficiency and performance. For all the experiments, we opt for LitePT-S with 12.7M of parameters.

    \subsection{Implementation details}
        In this section, we detail the main hyperparameters used to train LitePT. To achieve a good trade-off between performance and GPU consumption, point clouds for PICS, INLUT3D and 3DSES were subsampled to \emph{one centimeter}. For these three datasets, the normal were computed after the subsampling step to save time. Normals were estimated using a hybrid KD-tree search with a radius of \SI{7}{\centi \meter} and a maximum of 50 neighboring points. For S3DIS, we used the preprocessed data from Pointcept repository, for which normals were precomputed. For ScanNet, we used the Pointcept preprocessing pipeline.
        All models are trained with XYZ position and Normals.
        
        \paragraph{LitePT hyperparameters}

            \cref{tab:litept-hparams} summarizes the hyperparameters used for pretraining and finetuning of LitePT across the different datasets. Unless otherwise specified, all runs use the AdamW optimizer together with a OneCyleLR scheduler and a cosine annealing strategy, with \texttt{pct\_start}=0.05, \texttt{div\_factor}=10, and \texttt{final\_div\_factor}=1000.

            For PICS, we follow the configuration used for Structured3D and train LitePT for 200 epochs. We use the AdamW optimizer with a learning rate of 0.012 and a weight decay of 0.05. We employ a OneCycleLR scheduler with cosine annealing. The maximum learning rates are set to 0.012 for the main parameters and 0.0012 for block-level parameters.

            For ScanNet, we adopt the configuration released by the LitePT authors and train LitePT during 1200 epochs. We use the AdamW optimizer (lr=0.06 and weight decay=0.05) and a OneCycleLr scheduler.

        \begin{table}[b]
            \centering
            \caption{Pretraining and finetuning hyperparameters for LitePT across datasets. All configurations use AdamW with a OneCycleLR scheduler }
            \label{tab:litept-hparams}
            \footnotesize
            \setlength{\tabcolsep}{3pt}
            \begin{tabular}{lccccccc}
            \toprule
            Dataset & Epochs & %
            LR & Block LR & Weight decay & Batch & GPU \\
            \midrule
            IPCS      & 200  & %
            0.012 & 0.0012 & 0.05 & 48 & 4 \\
            ScanNet   & 1200 & %
            0.006 & 0.0006 & 0.05 & 12 & 1\\
            S3DIS$^\dagger$ & 3000 & %
            0.006 & 0.0006 & 0.05 & 12 &1 \\
            InLUT3D   & 200  & %
            0.006 & 0.0006 & 0.05 & 12 & 1 \\
            3DSES     & 200  & %
            0.006 & 0.0006 & 0.05 & 12 & 1\\
            \bottomrule
            \end{tabular}
            
            \vspace{2pt}
            \footnotesize{$^\dagger$LitePT was not officially trained on S3DIS. As LitePT is directly inspired by PointTransformerV3, we adopt the PTv3 configuration for training on this dataset.}
        \end{table}
        LitePT wasn't evaluated on S3DIS. Since LitePT is inspired by PointTransformerV3, we adopt the PointTransformerV3 training configuration for this dataset and train LitePT for 3000 epochs.
        For 3DSES and InLUT3D, we use a fixed training budget of 200 epochs. Both datasets are trained using the AdamW optimizer with a learning rate of 0.006 and a weight decay of 0.05, together with a OneCycleLR scheduler.

    \subsection{PICS pretraining results}

        \cref{tab:PICS_iou_litept} presents the IoU per-class obtained by LitePT on the validation set of PICS. LitePT obtains $82.4$mIoU on the validation set of PICS.
        For the second pretraining model we used ScanNet, and LitePT trained on XYZ coordinates and normals obtains $75.93$ mIoU on the validation set.

    \begin{table*}[t]
        \centering
        \caption{Lite PT per-class IoU (\%) on the PICS validation set. mIoU = 82.4\%.}
        \label{tab:PICS_iou_litept}
        \renewcommand{\arraystretch}{1.05}
        \setlength{\tabcolsep}{8pt}
        \begin{tabular}{@{}llr @{\hskip 0.7cm}llr @{\hskip 0.7cm}llr@{}}
        \toprule
        \textbf{ID} & \textbf{Class} & \textbf{IoU} & \textbf{ID} & \textbf{Class} & \textbf{IoU} & \textbf{ID} & \textbf{Class} & \textbf{IoU} \\
        \midrule
        0  & balloon           & 97.2 & 1 & \textit{bar chair}$^\dagger$ & --   & 2  & bathtub         & 99.3 \\
        3  & bed               & 98.2 & 4  & fridge          & 86.7 & 5  & blanket         & 90.6 \\
        6  & book column       & 94.7 & 7  & bookstack       & 94.0 & 8  & bottle          & 91.3 \\
        9  & bowl              & 88.2 & 10 & box comforter   & 93.6 & 11 & can             & 56.7 \\
        12 & cantilever stairs & 0.0  & 13 & ceiling         & 99.8 & 14 & ceiling light   & 94.9 \\
        15 & cell shelf        & 94.9 & 16 & chair           & 99.7 & 17 & chopsticks      & 12.8 \\
        18 & coffee table      & 96.3 & 19 & comforter       & 90.9 & 20 & cup             & 81.2 \\
        21 & desk              & 97.6 & 22 & desk lamp       & 97.5 & 23 & dishwasher      & 83.6 \\
        24 & floor             & 99.5 & 25 & floor lamp      & 98.2 & 26 & food bag        & 73.5 \\
        27 & foodbox           & 68.8 & 28 & fork            & 17.0 & 29 & fruit           & 96.7 \\
        30 & fruit container   & 48.5 & 31 & glass door      & 92.6 & 32 & hardware        & 91.3 \\
        33 & jar               & 76.0 & 34 & kitchen cabinet & 95.1 & 35 & kitchen island  & 86.6 \\
        36 & kitchen space     & 98.4 & 37 & knife           & 11.2 & 38 & large planter   & 99.8 \\
        39 & large shelf       & 94.7 & 40 & lite door       & 91.5 & 41 & louver door     & 94.5 \\
        42 & mattress          & 94.6 & 43 & meshed          & 85.5 & 44 & microwave       & 98.6 \\
        45 & mirror            & 33.3 & 46 & monitor         & 98.5 & 47 & nature trinkets & 87.5 \\
        48 & office chair      & 99.3 & 49 & oven            & 96.6 & 50 & pan             & 68.7 \\
        51 & panel door        & 93.6 & 52 & pillow          & 94.0 & 53 & planter         & 96.9 \\
        54 & plate             & 72.4 & 55 & pot             & 82.7 & 56 & rug             & 98.5 \\
        57 & sidetable         & 90.7 & 58 & bookcase        & 95.1 & 59 & cabinet         & 95.1 \\
        60 & sink              & 78.5 & 61 & coving          & 94.0 & 62 & base board      & 92.1 \\
        63 & sofa              & 99.7 & 64 & spiral stairs   & 35.2 & 65 & spoon           & 24.0 \\
        66 & standing sink     & 99.4 & 67 & straight stairs & 38.6 & 68 & table dining    & 94.5 \\
        69 & tap               & 81.7 & 70 & toilet          & 99.5 & 71 & towel           & 83.9 \\
        72 & tv                & 91.6 & 73 & tv stand        & 92.4 & 74 & vase            & 98.4 \\
        75 & wall              & 99.2 & 76 & wall art        & 57.3 & 77 & window          & 98.1 \\
        78 & wineglass         & 100.0 & 79 & \textit{scan artifacts}$^\dagger$ & -- & & & \\
        \bottomrule
        \end{tabular}
        
        {\footnotesize $^\dagger$ Class not evaluated or absent from the validation set.}
        \end{table*}

    \FloatBarrier
    
    \subsection{Finetuning on downstream datasets}

        In \cref{tab:3dses_main_litept}, we report the segmentation results of different LitePT models fine-tuned on 3DSES. The trends are similar to those observed with SPT in the main section. First, LitePT-PICS surpasses the LitePT trained from scratch by $+29.3$ mIoU. Second, LitePT-PICS also outperforms LitePT initialized from ScanNet weights with a $+1.9$ mIoU gap. This confirms that the benefit of PICS pretraining is not confined to a single specific architecture. %

        The results obtained on INLUT3D, reported in \cref{tab:inlut3d_main_litept}, show a similar trend with respect to training from scratch: pretraining LitePT on PICS improves performance by $+12$mIoU. However, on this benchmark, PICS pretraining performs on par with ScanNet pretraining ($63.4$ vs. $63.9$ mIoU).
        Note that this is largely  due to underperformance on a single class (``sofa'') and that LitePT-PICS still outperforms LitePT-SN on 13 classes over 18 in total.
        Nonetheless, the results presented in this section are consistent with the trend observed for SPT, where PICS pretraining also proved beneficial for LitePT and on-par or better than pretraining on the real-world ScanNet dataset.

        \begin{table*}
    \centering
    \caption{
    Semantic segmentation results on 3DSES (\textit{fixed-budget}) obtained with LitePT,
    averaged over 3 runs.
    PICS pretraining outperforms both scratch and ScanNet initialization across most classes.
    }
    \renewcommand{\tableclasslabel}[1]{\scriptsize{#1}}
    \setlength\tabcolsep{2pt}
    \begin{tabularx}{\linewidth}{lYYYYcYYYYYYYY}
    \toprule
            
            Model & 
            \tableclasslabel{clutter} & \tableclasslabel{column} & \tableclasslabel{covering} & \tableclasslabel{door} & \tableclasslabel{exit sign} & \tableclasslabel{heater} & \tableclasslabel{lamp} & \tableclasslabel{railing} & \tableclasslabel{slab} & \tableclasslabel{stair} & \tableclasslabel{wall} & \tableclasslabel{window} & 
            {\small mIoU} \\
            
            \midrule
            
            LitePT
            & 79.1
            & 0.0
            & 97.1
            & 76.1
            & 0.0
            & 24.1
            & 62.0
            & 3.1
            & 97.0
            & 0.8
            & 83.8
            & 16.1
            & 44.9 \\
            LitePT-SN %
            & 89.0
            & \textbf{58.6}
            & 97.5
            & 88.2
            & 72.9
            & \textbf{82.4}
            & 66.3
            & 61.0
            & 97.4
            & 0.4
            & 91.9
            & 63.8
            & 72.5 \\
            
            LitePT-PICS %
            & \textbf{90.2}
            & 58.3
            & \textbf{97.7}
            & \textbf{88.6}
            & \textbf{76.5}
            & 82.2
            & \textbf{70.4}
            & \textbf{61.1}
            & \textbf{97.7}
            & \textbf{7.0}
            & \textbf{92.2}
            & \textbf{68.2}
            & \textbf{74.2} \\
            \bottomrule
            
        \end{tabularx}
        \label{tab:3dses_main_litept}
\end{table*}

        \begin{table*}
\centering
\caption{
Semantic segmentation results on INLUT3D (\textit{fixed-budget}) obtained with LitePT,
averaged over 3 runs.
PICS pretraining outperforms both random and ScanNet initialization on the majority of classes, achieving comparable overall mIoU to ScanNet pretraining.
}
\renewcommand{\tableclasslabel}[1]{\scriptsize{#1}}
\resizebox{\textwidth}{!}{
\begin{tabular}{lcccccccccccccccccccc}
\toprule
Model
& \tableclasslabel{Ceiling}
& \tableclasslabel{Chair}
& \tableclasslabel{Column}
& \tableclasslabel{Device}
& \tableclasslabel{Dish}
& \tableclasslabel{Door}
& \tableclasslabel{Floor}
& \tableclasslabel{Lighting}
& \tableclasslabel{Other}
& \tableclasslabel{Plant}
& \tableclasslabel{Radiator}
& \tableclasslabel{Sofa}
& \tableclasslabel{Stairs}
& \tableclasslabel{Storage}
& \tableclasslabel{Table}
& \tableclasslabel{Wall}
& \tableclasslabel{Wallmounted}
& \tableclasslabel{Window}
& mIoU \\
\midrule
LitePT & 90.5 & 45.8 & 59.9 & 15.9 & 3.8 & 65.4 & 87.2 & 76.9 & 33.1 & 32.5 & 56.9 & 0.0 & 59.5 & 64.2 & 57.3 & 82.3 & 36.2 & 57.0 & 51.4 \\
LitePT-SN & 92.9 & \textbf{61.3} & 69.5 & \textbf{29.1} & 5.5 & 77.3 & 89.7 & 79.1 & 54.1 & 47.9 & 67.7 & \textbf{48.9} & \textbf{69.0} & 78.4 & 66.9 & 87.9 & 55.2 & \textbf{69.9} & \textbf{63.9} \\
LitePT-PICS & \textbf{93.1} & 61.0 & \textbf{71.9} & 25.1 & \textbf{6.8} & \textbf{78.4} & \textbf{90.9} & \textbf{79.5} & \textbf{57.7} & \textbf{54.2} & \textbf{69.6} & 22.0 & 68.4 & \textbf{79.6} & \textbf{68.8} & \textbf{88.2} & \textbf{56.5} & 69.5 & 63.4 \\
\bottomrule
\end{tabular}
}
\label{tab:inlut3d_main_litept}
\end{table*}

    \subsection{Limited Annotations}

        \cref{fig:limited_annotation_3dses} and \cref{fig:limited_annotation_inlut3d} present the results obtained by LitePT under limited annotation settings on 3DSES and INLUT3D, respectively. In this scenario, we evaluate the contribution of PICS when only a limited number of annotated points are available per scan, considering four annotation budgets: 200, 100, 50 and 20 labeled points per scan.
        
        As expected, segmentation accuracy of models trained from scratch degrade quickly when the number of labels decreases.
        In comparison, pretrained models show a significantly slower decrease and still outperform the models trained from scratch with 50 points per scan, both for 3DSES and INLUT3D.
        In these scenarios, pretraining on PICS consistently result in better mIoU than pretraining on ScanNet, although the effect remains modest (+0--3\% mIoU).
        \definecolor{colScratch}{HTML}{A6A6A6}  %
        \definecolor{colSN}{HTML}{ADD8E6}       %
        \definecolor{colPICS}{HTML}{FFA500}     %
        
        \begin{figure}[t]
        \centering
        \begin{tikzpicture}
        \begin{axis}[
            width=8.5cm,
            height=6cm,
            xlabel={Annotation budget (points per scan)},
            ylabel={Test mIoU (\%)},
            xlabel style={font=\small},
            ylabel style={font=\small, yshift=-4pt},
            xtick={0,1,2,3,4},
            xticklabels={All,200,100,50,20},
            x tick label style={font=\small},
            y tick label style={font=\small},
            ymin=20, ymax=75,
            enlarge x limits=0.12,
            ymajorgrids,
            grid style={gray!30},
            axis lines*=left,
            legend style={
                at={(0.5,1.12)}, anchor=south, legend columns=3, font=\small,
                /tikz/every even column/.append style={column sep=10pt},
                draw=none,
            },
            legend cell align={left},
        ]
        \addplot[
            color=colScratch, mark=*, mark size=2.5pt, line width=1.2pt,
            mark options={draw=black, fill=colScratch, line width=0.5pt},
        ] coordinates {
            (0,44.9) (1,39.5) (2,39.0) (3,32.2) (4,29.5)
        };
        \addlegendentry{Scratch}
        
        \addplot[
            color=colSN, mark=square*, mark size=2.5pt, line width=1.2pt,
            mark options={draw=black, fill=colSN, line width=0.5pt},
        ] coordinates {
            (0,72.5) (1,58.3) (2,60.5) (3,48.5) (4,40.7)
        };
        \addlegendentry{LitePT-SN}
        
        \addplot[
            color=colPICS, mark=triangle*, mark size=3pt, line width=1.4pt,
            mark options={draw=black, fill=colPICS, line width=0.5pt},
        ] coordinates {
            (0,74.2) (1,60.2) (2,63.9) (3,50.1) (4,40.8)
        };
        \addlegendentry{LitePT-PICS}
        
        \draw[<->, thick] (axis cs:4,28.9) -- (axis cs:4,40.8) %
            node[midway, left, font=\small] {\textcolor{orange}{+11.3}};
        
        \end{axis}
        \end{tikzpicture}
        \caption{Semantic segmentation performance (mIoU) on 3DSES as a function of the annotation budget (points labeled per scan). LitePT-PICS consistently matches or outperforms ScanNet pretraining, and the gap widens as the annotation budget shrinks, demonstrating PICS's effectiveness for label-efficient segmentation.}
        \label{fig:limited_annotation_3dses}
        \end{figure}
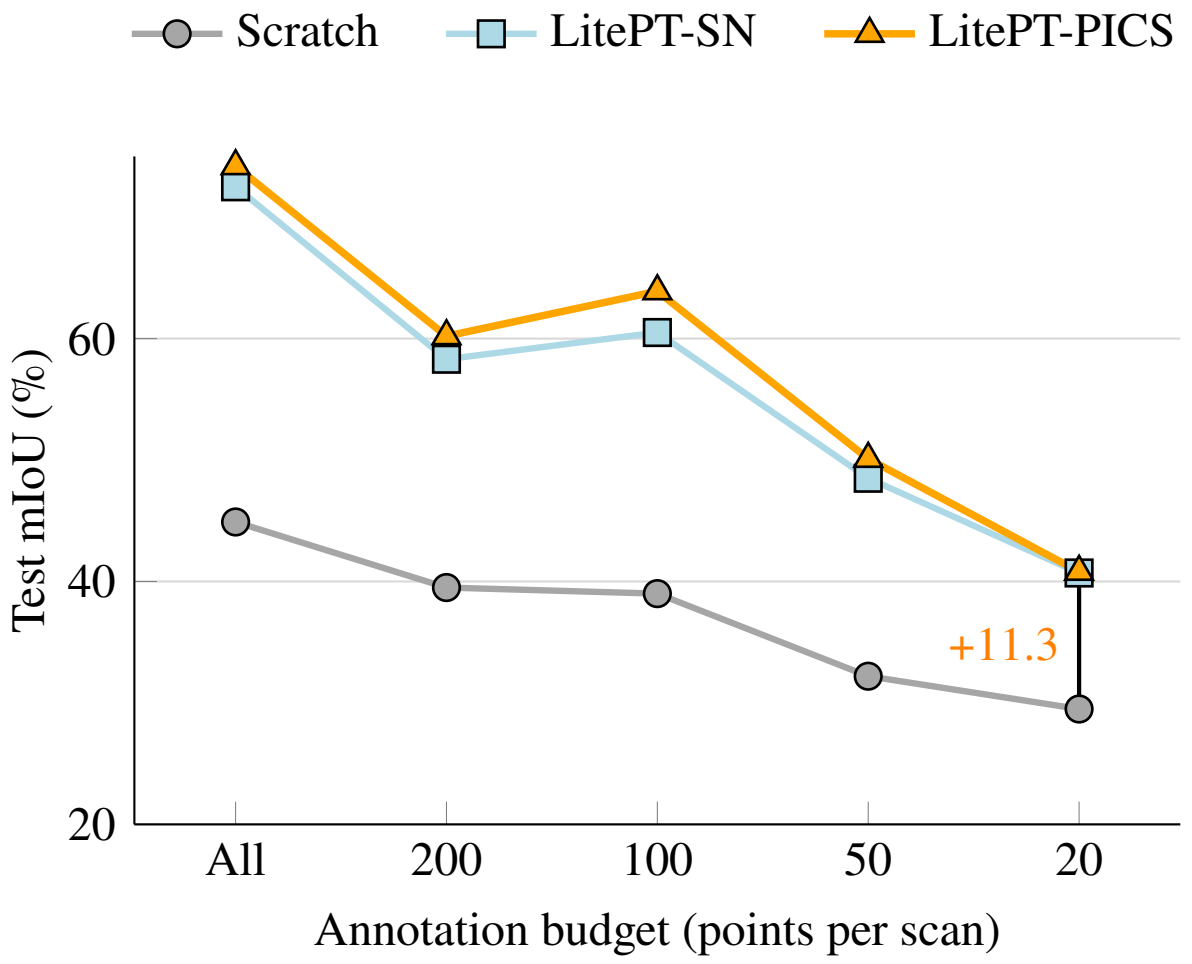

        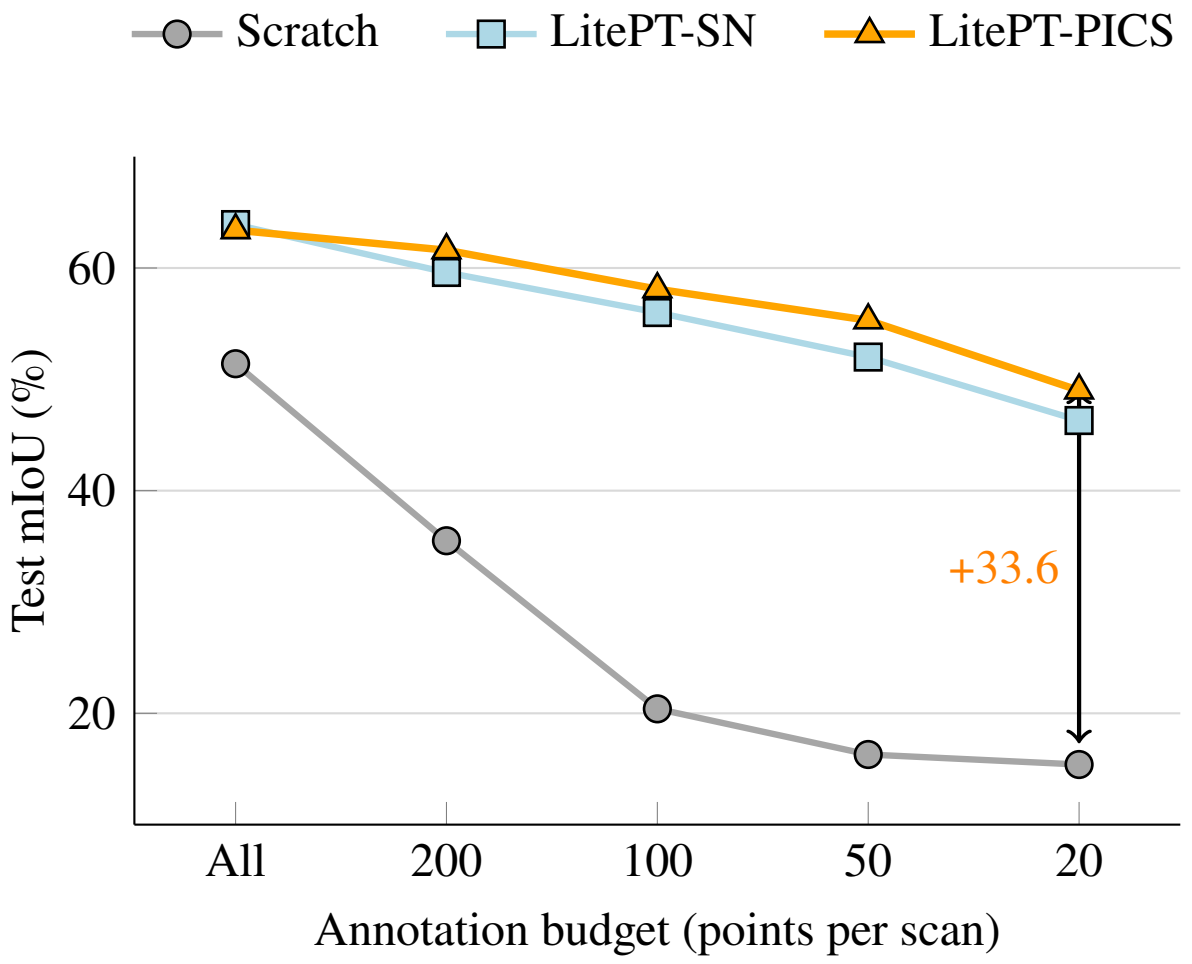
\begin{figure}
        \centering
        \begin{tikzpicture}
        \begin{axis}[
            width=8.5cm,
            height=6cm,
            xlabel={Annotation budget (points per scan)},
            ylabel={Test mIoU (\%)},
            xlabel style={font=\small},
            ylabel style={font=\small, yshift=-4pt},
            xtick={0,1,2,3,4},
            xticklabels={All, 200,100,50,20},
            x tick label style={font=\small},
            y tick label style={font=\small},
            ymin=10, ymax=70,
            enlarge x limits=0.12,
            ymajorgrids,
            grid style={gray!30},
            axis lines*=left,
            legend style={
                at={(0.5,1.12)}, anchor=south, legend columns=3, font=\small,
                /tikz/every even column/.append style={column sep=10pt},
                draw=none,
            },
            legend cell align={left},
        ]
        \addplot[
            color=colScratch, mark=*, mark size=2.5pt, line width=1.2pt,
            mark options={draw=black, fill=colScratch, line width=0.5pt},
        ] coordinates {
            (0,51.4) (1,35.5) (2,20.4) (3,16.3) (4,15.4)
        };
        \addlegendentry{Scratch}

        \addplot[
            color=colSN, mark=square*, mark size=2.5pt, line width=1.2pt,
            mark options={draw=black, fill=colSN, line width=0.5pt},
        ] coordinates {
            (0, 63.9) (1,59.6) (2,56.0) (3,52.0) (4,46.3)
        };
        \addlegendentry{LitePT-SN}
  
        \addplot[
            color=colPICS, mark=triangle*, mark size=3pt, line width=1.4pt,
            mark options={draw=black, fill=colPICS, line width=0.5pt},
        ] coordinates {
            (0,63.4) (1,61.6) (2,58.1) (3,55.3) (4,49.0)
        };
        \addlegendentry{LitePT-PICS}

        \draw[<->, thick] (axis cs:4,17.3) -- (axis cs:4,49.0)
            node[midway, left, font=\small] {\textcolor{orange}{+33.6}};
        
        \end{axis}
        \end{tikzpicture}
        \caption{Semantic segmentation performance (mIoU) on INLUT3D as a function of the annotation budget (points labeled per scan). LitePT-PICS consistently matches or outperforms ScanNet pretraining, and the gap widens as the annotation budget shrinks, demonstrating PICS's effectiveness for label-efficient segmentation.}
        \label{fig:limited_annotation_inlut3d}
        \end{figure}

\end{document}